\documentclass[11pt]{article}
\usepackage[margin=1in]{geometry}
\usepackage{amsmath,amssymb,amsthm}
\usepackage{booktabs,array}
\usepackage{natbib}
\usepackage{url}
\usepackage{microtype}
\usepackage{placeins}
\usepackage{listings}
\usepackage{xcolor}
\lstdefinelanguage{lean}{
  morekeywords={def,structure,inductive,abbrev,theorem,where,let,if,then,else,fun,instance,by,
    namespace,end,variable,Type,Prop,match,with},
  sensitive=true, morecomment=[l]{--}}
\newcommand{\leanfile}[2]{\par\smallskip\noindent{\footnotesize\textsf{#1}, #2}\par\nopagebreak}

\newtheorem{theorem}{Theorem}
\newtheorem{proposition}{Proposition}
\theoremstyle{definition}
\newtheorem{definition}{Definition}

\title{Linear-Attention Transformers Are Turing Complete:\\ A Machine-Checked Proof in Lean 4}
\author{Shaotong Sun}
\date{}

\begin{document}
\maketitle

\begin{abstract}
Linear attention replaces the softmax of a transformer with a dot product, so the whole past fits
in a fixed-size state matrix. Recent production models use it in most of their layers. We ask
whether such a model can carry out any computation, and prove in Lean~4 that it can. For every
partial recursive function $f$, there is one fixed transformer with a single layer that, given the
prompt $\mathtt{bos}\,\mathtt{a}^n$ and greedy chain-of-thought decoding over exact rational
numbers, halts exactly when $f(n)$ is defined and then outputs $f(n)$ in unary. This holds for
vanilla linear attention, normalized linear attention and the delta rule, and halting is
undecidable for all three. The proof simulates counter machines one token per step: the last token
carries the machine's label, and the attention state holds its counters. A Lean proof of Minsky's
theorem links counter machines to the partial recursive functions, and all proofs use only Lean's
standard axioms. With fixed precision the same models accept only regular languages, so precision
is the resource that must grow. Our constructions need $O(\log t)$ bits after $t$ tokens for
vanilla and normalized attention, and $O(t)$ bits for the delta rule. We compare the model part by
part with deployed linear-attention models and with earlier proofs, and we read unbounded
precision as an idealization of competence rather than a defect of the result.
\end{abstract}

\section{Introduction}
\label{sec:intro}

Large language models (LLMs) have revived one of the oldest questions in artificial
intelligence: should intelligence be built from explicit rules or learned from data? The
symbolic tradition holds that intelligence consists in manipulating symbols by formal
rules~\citep{newell1976computer}. The sub-symbolic, or connectionist, tradition instead builds
networks of simple neuron-like units that learn statistical regularities from
data~\citep{rumelhart1986pdp}, and today's LLMs are its most successful product. A classic
challenge to connectionism holds that a network can do genuinely rule-based work only by
implementing a symbolic architecture~\citep{fodor1988connectionism}. We ask a precise version of
the underlying question: can a modern neural sequence model carry out \emph{exactly} the
computation of any rule-following machine?

The standard yardstick here is Turing completeness. A class of models is Turing complete if it
can simulate every Turing machine, and so can, in principle, run any algorithm. Turing
completeness has been proved for recurrent networks with rational
weights~\citep{siegelmann1995computational} and for several kinds of transformer: hard-attention
transformers~\citep{perez2019turing,perez2021attention}, transformers that generate
chain-of-thought (CoT) tokens~\citep{merrill2024expressive}, and, most recently, softmax
transformers~\citep{jiang2026softmax}. In these transformer results, the model's memory is its
context window: every generated token stays in context, and attention may revisit the whole
transcript at every step.

We study \emph{linear-attention} transformers~\citep{katharopoulos2020transformers}, which
replace softmax attention with a running sum and can therefore run as recurrent networks with a
fixed-size state matrix. Three features make a Turing-completeness proof for this setting
especially informative.
\begin{itemize}
  \item \textbf{It matches how these layers are used.} At inference time, a linear-attention
  layer reads each token once, folds it into its state matrix, and never revisits the past.
  Production models such as Qwen3-Next~\citep{qwen2025next} and Kimi
  Linear~\citep{kimi2025linear} use such layers in three of every four layers, keeping some full
  attention because a fixed-size state struggles with precise retrieval~\citep{wen2025rnns}.
  Apart from unbounded precision, our theorem gives the model nothing beyond the resources of a
  deployed linear-attention layer: discrete tokens, generated one at a time, and one state
  matrix. Section~\ref{sec:simplifications} and Appendix~\ref{app:deployed} list where our model is simpler than deployed
  ones, and what that costs.
  \item \textbf{Its memory resembles a computer's.} Like a Turing machine's tape or a
  computer's memory, the state matrix is one shared memory that the network writes to and reads
  from at every step, rather than an ever-growing transcript. In our constructions it holds the
  registers of a counter machine~\citep{minsky1967computation}.
  \item \textbf{Finite precision plays the role of finite RAM.} With fixed-precision arithmetic,
  the state matrix can hold only finitely many values, so a deployed model is a finite-state
  machine. So is every physical computer, yet we call computers universal under the
  idealization that their memory can grow. A layer's memory is the number of entries in its
  state matrix times their precision. Enlarging the matrix means changing the weights, which
  gives a different model, so for a fixed model the resource that must grow is precision. In
  our vanilla construction the entries are integers bounded by the number of steps, so the
  required precision grows only logarithmically, like the bits of a counter in an ordinary
  computer.
\end{itemize}

\paragraph{Contributions.}
We define linear-attention transformers over exact rational arithmetic in the Lean~4 proof
assistant~\citep{moura2021lean4}, building on Mathlib~\citep{mathlib2020}, and prove the
following.
\begin{enumerate}
  \item \textbf{Turing completeness of three variants.} Vanilla linear attention, normalized
  linear attention, and the delta rule of DeltaNet~\citep{yang2024parallelizing} (Gated
  DeltaNet~\citep{yang2025gated} with its decay gate held at $1$) are each Turing complete. For every partial recursive function
  $f : \mathbb{N} \rightharpoonup \mathbb{N}$, there is a fixed single-layer transformer that, on
  the prompt $\mathtt{bos}\,\mathtt{a}^n$, halts exactly when $f(n)$ is defined and then outputs
  $f(n)$ in unary. The proof is a real-time simulation of counter machines: one generated token per machine
  step.
  \item \textbf{Undecidable halting.} As a corollary, for each variant there is a single
  transformer for which no algorithm decides, given $n$, whether it halts on
  $\mathtt{bos}\,\mathtt{a}^n$.
  \item \textbf{Minsky's theorem in Lean.} To connect counter machines to the partial recursive
  functions, we compile Mathlib's presentation of them into counter machines and prove the
  compiler correct, so the development needs no external computability library.
\end{enumerate}
All proofs are machine-checked. The main statements are restated in a separate file that imports
only Mathlib, and a checker confirms that the proved theorems match them exactly. All 2,212
declarations depend only on Lean's three standard axioms. To our knowledge,
this is the first machine-checked proof of Turing completeness for linear-attention
transformers, and the first Turing-completeness result for the delta rule.

Philosophically, the result exhibits a symbolic machine realized exactly inside a sub-symbolic
architecture. We read its idealization of unbounded precision through Chomsky's distinction
between competence and performance~\citep{chomsky1965aspects}. Like a speaker's unbounded
linguistic competence, or Turing's idealized human computer with unlimited
paper~\citep{turing1936computable}, the theorem describes what the architecture can do in
principle. It does not claim that trained models implement such constructions; they probably
do not.

Section~\ref{sec:related} reviews related work. Section~\ref{sec:defs} defines the model and
states the main theorem, Section~\ref{sec:construction} gives the construction,
Section~\ref{sec:lean} describes the Lean development, how each part of the architecture is
formalized, and what a reader must trust, and
Section~\ref{sec:discussion} returns to the philosophical questions. Appendix~\ref{app:deployed} compares
every part of a deployed linear-attention model with our model, and Appendix~\ref{app:lean} sets the
Lean code of each part of our model beside its usual definition.

\section{Related Work}
\label{sec:related}

\paragraph{Neural networks and Turing completeness.}
\citet{mcculloch1943logical} modeled neurons as logic gates, and
\citet{kleene1956representation} showed that finite networks of such neurons are exactly finite
automata. Unbounded computation therefore needs an unbounded resource.
\citet{siegelmann1995computational} proved that recurrent networks with rational weights, whose
activations may need unbounded precision, simulate any Turing machine; with real weights, such
networks compute beyond the Turing limit~\citep{siegelmann1994analog}. \citet{chung2021turing}
instead bound the precision and let the network grow. We follow the rational,
unbounded-precision setting of Siegelmann and Sontag, with a model of fixed size.

\paragraph{Turing completeness of transformers.}
\citet{perez2019turing,perez2021attention} proved Turing completeness for hard-attention
transformers over the rationals, and \citet{bhattamishra2020computational} gave a simpler
proof. Later work treats chain of thought as the source of unbounded
computation~\citep{feng2023towards,li2024chain,merrill2024expressive}; for example,
\citet{merrill2024expressive} relate the number of CoT steps to standard complexity classes.
\citet{nowak2024representational} show that recurrent and transformer language models with CoT
can represent the same distributions over strings as probabilistic Turing machines. Their
recurrent networks are Elman networks, whose state update is nonlinear; the state update of linear
attention is linear in the state.
\citet{jiang2026softmax} gave the first proof for softmax CoT transformers, by simulating
counter machines through counting. Their result covers unary and letter-bounded inputs, and
needs relative positional encodings for arbitrary inputs. Our construction is the
linear-attention counterpart of this counting idea, except that the counts live in a fixed-size
state rather than in a growing context. Other routes to unbounded computation include looping a
block of layers~\citep{giannou2023looped} and prompting a fixed
model~\citep{qiu2025ask,schuurmans2024autoregressive}.

\paragraph{What earlier proofs assume.}
Turing-completeness proofs idealize the model in similar ways; Table~\ref{tab:precedents}
compares the main ones with ours, and \citet{strobl2024survey} survey these choices more
broadly. All use hand-set weights and unbounded generation, most omit normalization layers,
and all but the most recent rely on exact arithmetic or on precision that grows with the
computation. Most also
replace softmax with hard attention, which \citet{jiang2026softmax} call a rather unrealistic
assumption, and several use nonstandard positional encodings~\citep{li2025constant}.
The proofs also differ in what they simulate and in where the simulated machine's unbounded
memory lives. Most transformer proofs keep it in the growing context, which the model reads back
with attention. \citet{siegelmann1995computational} and \citet{bhattamishra2020computational}
keep it instead in numbers of unbounded precision inside one fixed-size vector: an RNN state, or
a vector fed back from the previous step. Our construction also keeps it in numbers inside a
fixed-size state, but that state is the attention memory, and only tokens are fed back.
More recent work moves the growing resource out of the numbers. \citet{li2025constant} prove
that a softmax transformer with constant precision is Turing complete if its context window
can grow, and \citet{brosamle2026expressive} reach low-precision softmax attention by letting
depth and width grow logarithmically. A linear-attention model has neither option: its
context is a fixed-size state, so precision is the resource that must grow
(Section~\ref{sec:simplifications}).

\begin{table}[htb]
  \centering
  \footnotesize
  \renewcommand{\arraystretch}{1.2}
  \setlength{\tabcolsep}{3pt}
  \begin{tabular}{@{}>{\raggedright\arraybackslash}p{0.13\textwidth}>{\raggedright\arraybackslash}p{0.10\textwidth}>{\raggedright\arraybackslash}p{0.12\textwidth}>{\raggedright\arraybackslash}p{0.10\textwidth}>{\raggedright\arraybackslash}p{0.14\textwidth}>{\raggedright\arraybackslash}p{0.12\textwidth}>{\raggedright\arraybackslash}p{0.11\textwidth}>{\raggedright\arraybackslash}p{0.07\textwidth}@{}}
    \toprule
    Work & Simulates & Memory & Attention & Arithmetic & Normalization & Nonlinearity & Fed back \\
    \midrule
    \citet{siegelmann1995computational} & Turing machine, via two stacks & numbers in the RNN state & none (RNN) & exact rationals, unbounded & none & clamp to $[0,1]$ & nothing \\
    \citet{perez2021attention} & Turing machine & context & hard & exact rationals; $O(\log t)$ bits suffice & omitted & clamp to $[0,1]$ & real vectors \\
    \citet{bhattamishra2020computational} & an RNN & numbers in a fed-back vector & hard & exact rationals, unbounded & omitted & clamp to $[0,1]$ & real vectors \\
    \citet{merrill2024expressive} & Turing machine & context & averaging hard & $O(\log t)$ bits & projected pre-norm & ReLU & tokens \\
    \citet{qiu2025ask} & two-tape Post--Turing machine & context & hard & exact; $O(\log t)$ bits & simplified, as a gadget & ReLU & tokens \\
    \citet{jiang2026softmax} & counter machine & token counts in the context & softmax, scaled by $\log n$ & exact & omitted & ReLU or step & tokens \\
    \citet{li2025constant} & Post machine (a queue) & context window & hard & constant bits; context grows & omitted & ReLU & tokens \\
    This work & counter machine & numbers in a fixed-size state & linear, as defined & exact rationals; $O(\log t)$ or $O(t)$ bits & omitted & ReLU; clamped gates & tokens \\
    \bottomrule
  \end{tabular}
  \caption{Assumptions behind Turing-completeness proofs for neural sequence models. All use
  hand-set weights and unbounded generation. ``Simulates'' is the machine the construction simulates
  step by step, and ``Memory'' is where that machine's unbounded memory is kept. ``Fed back'' is what passes from one step to the
  next besides the model's memory: discrete tokens, or real-valued vectors. \citet{merrill2024expressive}
  characterize polynomial-time computation rather than claiming Turing completeness.}
  \label{tab:precedents}
\end{table}

\paragraph{Linear attention and its expressivity.}
\citet{katharopoulos2020transformers} introduced linear attention and observed that its causal
form is a recurrent network. \citet{schlag2021linear} connected it to fast weight programmers and
proposed the delta-rule update, which was later scaled up in DeltaNet~\citep{yang2024parallelizing}
and Gated DeltaNet~\citep{yang2025gated}; Kimi Linear's attention extends the
latter~\citep{kimi2025linear}. \citet{irie2023practical} show that many results for standard
transformers transfer to linear transformers, including the recognition of some counter
languages. Without CoT, linear RNNs and state-space models face sharp limits on state
tracking~\citep{merrill2024illusion,sarrof2024expressive}, which negative eigenvalues in the
state update partly lift~\citep{grazzi2025unlocking}, and a fixed-size state limits in-context
retrieval~\citep{wen2025rnns}. Closest to our work, \citet{li2026efficiently} show that a
transformer augmented with one linear-RNN layer efficiently simulates Word RAM programs with
CoT; their model keeps hard-attention layers, while ours uses linear attention alone. On the
engineering side, \citet{agrawal2026qwenputer} compiled a working RISC-V CPU into the weights of
Qwen3.5, using its Gated DeltaNet state as RAM. That memory is bounded, so the result is a finite
machine rather than a universal one.

\paragraph{Counter machines and machine-checked computability.}
\citet{minsky1961recursive,minsky1967computation} showed that counter machines are universal,
and \citet{shepherdson1963computability} showed that register machines compute exactly the
partial recursive functions. Trained LSTMs also recognize simple non-regular languages by
counting~\citep{weiss2018practical}. Computability theory has been formalized in several proof
assistants, including Lean's Mathlib~\citep{carneiro2019formalizing},
Coq~\citep{forster2020coq}, and Isabelle/HOL~\citep{xu2013mechanising}; the Coq and Isabelle
libraries include counter or register machines. We use Mathlib's notion of one transition system
simulating another (\texttt{StateTransition.Respects}) to show that the transformer and the
counter machine halt together, and Mathlib's \texttt{Nat.Partrec'} basis as the source of our
compiler to counter machines.
\citet{coppola2026bayesian} reports a Lean~4 proof that a transformer agent is Turing complete,
by simulating Boolean circuits; it does not treat linear attention.
To our knowledge, no earlier work machine-checks a Turing-completeness proof for linear
attention.

\paragraph{Symbolic and sub-symbolic AI.}
The physical symbol system hypothesis~\citep{newell1976computer} holds that symbol manipulation
is necessary and sufficient for general intelligence; connectionism challenged it with learned,
distributed representations~\citep{rumelhart1986pdp}. \citet{fodor1988connectionism} argued that
networks can explain systematic, productive thought only by implementing a classical
architecture, while \citet{smolensky1988proper} and \citet{smolensky2006harmonic} proposed that
symbolic structure is realized at a higher level of description of neural computation. On
language, \citet{chomsky1957syntactic} argued that finite-state models are inadequate,
\citet{shieber1985evidence} showed that natural language is not even context-free, and
\citet{chomsky1965aspects} separated idealized competence from performance. The critique of LLMs
by \citet{chomsky2023false} targets how they learn and their lack of explanation, not their
computational power. Our result bears most directly on the implementation debate: it exhibits a
symbolic machine realized exactly in a sub-symbolic architecture.

\section{The Model and the Main Theorem}
\label{sec:defs}

This section defines everything needed to state the main theorem. Each definition follows the
Lean code closely, and we name the Lean file next to it. All numbers are exact rationals; there
is no rounding anywhere. Vectors are indexed by finite types, so ``dimension $D$'' means a
finite index set $D$ and a vector $x \in \mathbb{Q}^D$. Section~\ref{sec:formalization} pairs each part of the model with its
Lean definition and explains why it is modeled that way.

\subsection{Softmax attention and linear attention}
\label{sec:softmax-vs-linear}

A standard transformer~\citep{vaswani2017attention} uses softmax attention. At position $t$, a
head compares its query $q_t$ with the key $k_i$ of every position $i \le t$ and returns a
weighted average of their values:
\[
  o_t \;=\; \sum_{i \le t} \frac{\exp(q_t \cdot k_i / \sqrt{d})}{\sum_{j \le t}
  \exp(q_t \cdot k_j / \sqrt{d})}\; v_i .
\]
To compute this, the model must keep every past key and value, so its memory grows with the
context, and each new token costs time proportional to $t$.

Linear attention~\citep{katharopoulos2020transformers} changes one thing: it replaces the
similarity $\exp(q \cdot k / \sqrt{d})$ by a dot product of feature vectors,
$\phi(q) \cdot \phi(k)$. We take $\phi$ to be the identity, so the similarity is $q \cdot k$. Because
this is linear, the sum over the past can be kept as a single matrix:
\[
  \sum_{i \le t} (q_t \cdot k_i)\, v_i \;=\; \Big( \sum_{i \le t} v_i k_i^{\top} \Big)\, q_t
  \;=\; S_t\, q_t,
  \qquad S_t = S_{t-1} + v_t k_t^{\top}.
\]
So the head never looks back: it folds each token into $S_t$ once and reads $S_t$ with the
current query. Lean checks this identity (\texttt{S1}, Section~\ref{sec:heads}).
Table~\ref{tab:attention-forms} compares the forms we use with softmax attention. The normalized
form divides by the total similarity, as softmax does; the vanilla form drops the division; and
the delta rule changes the update itself, so it has only the recurrent form.

\begin{table}[htb]
  \centering
  \small
  \renewcommand{\arraystretch}{1.35}
  \begin{tabular}{@{}lll@{}}
    \toprule
    Attention & Output at position $t$ & Memory after $t$ tokens \\
    \midrule
    Softmax & $\displaystyle \sum_{i \le t} \frac{\exp(q_t \cdot k_i/\sqrt{d})}{\sum_{j \le t}\exp(q_t \cdot k_j/\sqrt{d})}\, v_i$ & every $k_i, v_i$ (grows with $t$) \\ \addlinespace[6pt]
    Normalized linear & $\displaystyle \sum_{i \le t} \frac{q_t \cdot k_i}{\sum_{j \le t} q_t \cdot k_j}\, v_i = \frac{S_t q_t}{z_t \cdot q_t}$ & $S_t = S_{t-1} + v_t k_t^{\top}$, \ $z_t = z_{t-1} + k_t$ \\ \addlinespace[6pt]
    Vanilla linear & $\displaystyle \sum_{i \le t} (q_t \cdot k_i)\, v_i = S_t q_t$ & $S_t = S_{t-1} + v_t k_t^{\top}$ \\ \addlinespace[4pt]
    Delta rule & $S_t q_t$ & $S_t = \alpha_t S_{t-1}(I - \beta_t k_t k_t^{\top}) + \beta_t v_t k_t^{\top}$ \\
    \bottomrule
  \end{tabular}
  \caption{Softmax attention and the three linear-attention heads we use. Linear attention
  replaces $\exp(q \cdot k/\sqrt{d})$ by $q \cdot k$, so the past can be kept in a fixed-size
  memory $S_t$ (and $z_t$), updated once per token.}
  \label{tab:attention-forms}
\end{table}

\subsection{Attention heads}
\label{sec:heads}

An attention head reads from and writes to the residual stream $x \in \mathbb{Q}^D$. It has a
query map $W_Q$, a key map $W_K$, a value map $W_V$ and an output map $W_O$. For the current
position it computes the query $q = W_Q x$, the key $k = W_K x$ and the value $v = W_V x$.
Instead of storing the past, the head keeps a \emph{memory}: a matrix $S$ (values $\times$ keys)
and a vector $z$ (the running sum of keys, which only normalized heads read). Both start at
zero. We consider three heads.

\begin{itemize}
  \item \textbf{Vanilla linear attention}~\citep{katharopoulos2020transformers}. The write is
  $S \leftarrow S + v k^{\top}$ and $z \leftarrow z + k$. The readout is $S q$.
  \item \textbf{Normalized linear attention}. The write is the same. The readout is
  $S q / (z \cdot q)$. In Lean, $0^{-1} = 0$, so a construction must keep $z \cdot q$ positive.
  \item \textbf{The delta rule}~\citep{schlag2021linear}, as used in
  DeltaNet~\citep{yang2024parallelizing} and Gated DeltaNet~\citep{yang2025gated}. The write is
  \[
    S \leftarrow \alpha\, S\,(I - \beta\, k k^{\top}) + \beta\, v k^{\top},
  \]
  where the gates $\alpha, \beta \in [0,1]$ depend on the input:
  $\alpha = \mathrm{clamp}_{[0,1]}(w_\alpha \cdot x + b_\alpha)$, and likewise for $\beta$.
  The clamp is a rational stand-in for the sigmoid used in practice. The readout is $S q$.
\end{itemize}

In every case the head adds $W_O$ times its readout to the residual stream. Two sanity checks
are proved in Lean. First, the recurrent form of vanilla attention equals the familiar parallel
form: $\big(\sum_i v_i k_i^{\top}\big) q = \sum_i (q \cdot k_i)\, v_i$ (\texttt{S1}). Second,
with a one-hot key $e_r$ and $\alpha = \beta = 1$, a delta-rule write overwrites column $r$ of
$S$ with $v$ and leaves every other column alone (\texttt{S2}). This is the ``RAM'' behavior
that \citet{agrawal2026qwenputer} exploit.

\subsection{Transformers}
\label{sec:transformer}

A \emph{transformer} has a vocabulary $V$, an embedding $E : V \to \mathbb{Q}^D$, a list of
layers, and an unembedding matrix $U \in \mathbb{Q}^{V \times D}$. The embedding depends on the
token only: there is no positional encoding and no layer normalization. A layer has a family of
attention heads and a feed-forward network
$\mathrm{FFN}(y) = W_2\, \mathrm{ReLU}(W_1 y + b_1) + b_2$. A token passes through a layer as
follows. Every head first writes the current position into its memory, so attention includes
the current token. Then every head reads, and the readouts are added to the residual stream:
$y = x + \sum_h \mathrm{read}_h(x)$. Finally the feed-forward network is applied residually,
giving $y + \mathrm{FFN}(y)$. The logits are $U$ times the final residual vector. We call a transformer \emph{vanilla}, \emph{normalized} or \emph{delta} when all of
its heads are of that kind.

For comparison, a typical block of a deployed model normalizes its input before each
sublayer, for example with RMSNorm~\citep{zhang2019rmsnorm}, and uses a gated feed-forward
network such as SwiGLU~\citep{shazeer2020glu}. Side by side, with $x$ the block's input:
\[
  \begin{array}{l@{\qquad}l}
    \text{deployed block:} & h = x + \mathrm{Attn}(\mathrm{Norm}(x)), \quad
      y = h + \mathrm{FFN}_{\mathrm{SwiGLU}}(\mathrm{Norm}(h)),\\[2pt]
    \text{our block:} & h = x + \mathrm{Attn}(x), \quad y = h + \mathrm{FFN}_{\mathrm{ReLU}}(h),
  \end{array}
\]
where $\mathrm{FFN}_{\mathrm{SwiGLU}}(y) = W_2\big(\mathrm{SiLU}(W_1 y) \odot W_3 y\big)$ and
$\mathrm{FFN}_{\mathrm{ReLU}}(y) = W_2\, \mathrm{ReLU}(W_1 y + b_1) + b_2$. Inside the attention
sublayer, deployed linear-attention heads also add short convolutions, normalized queries and
keys, and an output gate. Section~\ref{sec:simplifications} discusses each difference and what
it costs.

Run on a sequence, this model is a recurrent network. Its state is the memory of every head,
plus the final residual vector of the most recent token, which is used only to compute the
logits. Lean packages the per-token forward pass as a recurrent language model
(\texttt{Transformer.toRecLM}) and proves that processing a token never reads the previous
token's output vector (\texttt{feed\_out\_irrelevant}). So the only information passed from one
step to the next, besides the attention memory, is the discrete token itself.

\subsection{Chain-of-thought decoding}
\label{sec:decoding}

Decoding is greedy. A decoding convention marks some tokens as \emph{stop} tokens and some as
\emph{output} tokens. Given a nonempty prompt, the model reads the prompt. Then, at each step:
if the last token is a stop token, decoding stops; otherwise the model computes its logits,
takes the token with the largest logit (ties go to the first token in a fixed order of $V$),
appends it, and feeds it back. Nothing else happens outside the model.

The \emph{result} of a run is the number of output tokens generated. Prompt tokens do not
count. If decoding never stops, the result is undefined. Formally, \texttt{RecLM.run} returns a
partial natural number (\texttt{Part}~$\mathbb{N}$), defined with Mathlib's
\texttt{StateTransition.eval}, which runs a step function until it returns nothing.

\subsection{Counter machines}
\label{sec:counter}

A $k$-counter machine~\citep{minsky1967computation} has a finite set of labels, a start label,
and one instruction per label. There are four instructions:
\begin{itemize}
  \item $\mathtt{inc}\ r\ \ell'$: add one to counter $r$ and go to $\ell'$;
  \item $\mathtt{jzdec}\ r\ \ell_z\ \ell_p$: if counter $r$ is zero, go to $\ell_z$; otherwise
  subtract one from it and go to $\ell_p$;
  \item $\mathtt{out}\ \ell'$: emit one unit of output and go to $\ell'$;
  \item $\mathtt{halt}$: stop.
\end{itemize}
On input $n$, counter $0$ starts at $n$ and every other counter starts at $0$. The result is the
number of $\mathtt{out}$ instructions executed before halting, and it is undefined if the machine
never halts. A machine \emph{computes} a partial function $f : \mathbb{N} \rightharpoonup
\mathbb{N}$ if its result on every input $n$ equals $f(n)$.

This input and output convention is unary on both sides, and it matches the transformer's: the
input is a prompt with $n$ copies of one token, and the output is a count of output tokens.

\subsection{The main theorem}
\label{sec:main-theorem}

\begin{definition}[\texttt{LinAttnComputable}]
\label{def:computable}
A partial function $f : \mathbb{N} \rightharpoonup \mathbb{N}$ is \emph{computed by a
one-layer vanilla linear-attention transformer} if there are a finite vocabulary $V$, finite
dimensions, a transformer $T$ with exactly one layer whose heads are all vanilla, a decoding
convention, and two tokens $\mathtt{bos}, \mathtt{a} \in V$, such that for every
$n \in \mathbb{N}$, greedy decoding from the prompt $\mathtt{bos}\,\mathtt{a}^n$ has result
$f(n)$.
\end{definition}

The definitions \texttt{DeltaComputable} and \texttt{NormAttnComputable} are the same with
``vanilla'' replaced by ``delta'' and ``normalized''. Two features matter. First, the
transformer is chosen \emph{before} $n$: its weights and dimensions may depend on $f$ but not on
the input. Second, the equation $\mathrm{result} = f(n)$ is an equation of partial values, so it
says two things at once: decoding stops exactly when $f(n)$ is defined, and then it has
generated exactly $f(n)$ output tokens.

\begin{theorem}[Turing completeness; \texttt{D5}, \texttt{D5\_delta}, \texttt{D5\_normalized}]
\label{thm:main}
Every partial recursive function $f : \mathbb{N} \rightharpoonup \mathbb{N}$ is computed by a
one-layer vanilla linear-attention transformer, by a one-layer delta-rule transformer, and by a
one-layer normalized linear-attention transformer.
\end{theorem}

Here ``partial recursive'' is Mathlib's \texttt{Nat.Partrec}. The partial recursive functions
are exactly the functions that Turing machines compute, so Theorem~\ref{thm:main} is Turing
completeness in the usual sense.

\begin{theorem}[Undecidable halting; \texttt{D6}, \texttt{D6\_delta}, \texttt{D6\_normalized}]
\label{thm:halting}
For each of the three head types there is a one-layer transformer $T$ of that type, with a
decoding convention and tokens $\mathtt{bos}, \mathtt{a}$, such that the set of $n$ for which
greedy decoding of $T$ from $\mathtt{bos}\,\mathtt{a}^n$ stops is not computable.
\end{theorem}

Both theorems are proved unconditionally in Lean. They rest on a third theorem, which we also
prove (Section~\ref{sec:minsky}).

\begin{theorem}[Minsky's theorem; \texttt{Minsky.minskyUniversality}]
\label{thm:minsky}
Every partial recursive function $f : \mathbb{N} \rightharpoonup \mathbb{N}$ is computed by
some counter machine.
\end{theorem}

\paragraph{How much precision.}
Exact arithmetic is the main idealization behind Theorem~\ref{thm:main}, and some idealization of
this kind cannot be avoided. The reason is the following result.

\begin{proposition}[Finite state means regular; \texttt{D2}]
\label{prop:finite}
Let a model read one token at a time from a fixed start state. If it reaches only finitely many
states, then for any acceptance criterion on states, the token strings it accepts form a regular
language.
\end{proposition}

A fixed model whose numbers have fixed precision has only finitely many states, because its state
is a fixed number of such numbers. By Proposition~\ref{prop:finite}, such a model accepts only
regular languages, so it is not Turing complete. \texttt{D1} shows this directly for a delta-rule
memory: with one-hot keys, $\alpha = \beta = 1$ and values from a finite set, it reaches only
finitely many states. Transformer proofs with bounded precision escape by letting the context
window grow (Table~\ref{tab:precedents}), but a linear-attention model reads its past only through
a fixed-size state. So for one fixed model, precision is the resource that must grow.

Our constructions need little of it. After $t$ tokens, Route~A's state holds the counters, which
are integers at most $t$, so $O(\log t)$ bits suffice. Route~C reads $c_r/t$ and $1/t$, which also
need $O(\log t)$ bits. Route~B's slots hold $1 - 2^{-a_r}$, and its decision value can be as small
as $\tfrac14 \cdot 2^{-b_r}$, so it needs $O(t)$ bits (Table~\ref{tab:routes}). Lean proves what
each state holds and that each decision value has the right sign (\texttt{decB\_bounds},
\texttt{decC\_bounds}). The bit counts, and the size of Route~B's smallest decision value, are
worked out on paper: the Lean model computes over all of $\mathbb{Q}$ and does not count bits.
Here $t$ is the length of the prompt plus the number of machine steps. A counter machine can need
far more steps than a Turing machine that computes the same function, and we do not bound one by
the other.

\paragraph{What we do not claim.}
We do not prove the converse, that these transformers compute \emph{only} partial recursive
functions. It is intuitively clear, because every step is exact rational arithmetic, but it is
not formalized; so we claim Turing completeness, not Turing equivalence. We also make no claim
about trained models. Our weights are written by hand, and Section~\ref{sec:discussion}
discusses what follows from that.

\section{The Construction}
\label{sec:construction}

The proof has two halves. The first half (Sections~\ref{sec:tokens}--\ref{sec:routeB}) shows
that a one-layer transformer of each type simulates any given counter machine, one generated
token per machine step. The second half (Section~\ref{sec:minsky}) proves Minsky's theorem in
Lean, so that counter machines cover every partial recursive function.

\subsection{Machine moves as tokens}
\label{sec:tokens}

The transformer's vocabulary has a beginning token $\mathtt{bos}$, an input token $\mathtt{a}$,
and one token $\langle \ell, o \rangle$ for each label $\ell$ and each \emph{operation}
$o \in \{\mathtt{noop}, \mathtt{inc}\ r, \mathtt{dec}\ r, \mathtt{emit}\}$. The token
$\langle \ell, o \rangle$ means ``the machine has just moved to label $\ell$, and the move did
$o$''. The machine's next move is a function of its current label and counters:
$\mathtt{inc}\ r\ \ell'$ gives $\langle \ell', \mathtt{inc}\ r \rangle$; $\mathtt{out}\ \ell'$
gives $\langle \ell', \mathtt{emit} \rangle$; and $\mathtt{jzdec}\ r\ \ell_z\ \ell_p$ gives
$\langle \ell_z, \mathtt{noop} \rangle$ if counter $r$ is zero and
$\langle \ell_p, \mathtt{dec}\ r \rangle$ otherwise.

The prompt $\mathtt{bos}\,\mathtt{a}^n$ loads the input: both tokens count as being at the start
label, and each $\mathtt{a}$ acts as $\mathtt{inc}\ 0$. The stop tokens are the tokens whose
label holds $\mathtt{halt}$, and the output tokens are those whose operation is $\mathtt{emit}$.
So the result of decoding counts exactly the machine's $\mathtt{out}$ steps.
Table~\ref{tab:double} shows a run.

\begin{table}[t]
  \centering
  \small
  \textbf{(a)} The machine \texttt{double}, which computes $n \mapsto 2n$ with one counter.\\[4pt]
  \begin{tabular}{@{}ll@{}}
    \toprule
    Label & Instruction \\
    \midrule
    $0$ & $\mathtt{jzdec}\ 0\ 3\ 1$ \\
    $1$ & $\mathtt{out}\ 2$ \\
    $2$ & $\mathtt{out}\ 0$ \\
    $3$ & $\mathtt{halt}$ \\
    \bottomrule
  \end{tabular}

  \vspace{12pt}
  \textbf{(b)} Greedy decoding from the prompt $\mathtt{bos}\,\mathtt{a}\,\mathtt{a}$, so $n = 2$.\\[4pt]
  \begin{tabular}{@{}lccll@{}}
    \toprule
    Step & Label & Counter $0$ & What happens & Token generated \\
    \midrule
    prompt & $0$ & $0 \to 2$ & $\mathtt{bos}\,\mathtt{a}\,\mathtt{a}$ loads the input & --- \\
    $1$ & $0$ & $2$ & not zero: decrement, go to $1$ & $\langle 1, \mathtt{dec}\,0 \rangle$ \\
    $2$ & $1$ & $1$ & emit, go to $2$ & $\langle 2, \mathtt{emit} \rangle$ \\
    $3$ & $2$ & $1$ & emit, go to $0$ & $\langle 0, \mathtt{emit} \rangle$ \\
    $4$ & $0$ & $1$ & not zero: decrement, go to $1$ & $\langle 1, \mathtt{dec}\,0 \rangle$ \\
    $5$ & $1$ & $0$ & emit, go to $2$ & $\langle 2, \mathtt{emit} \rangle$ \\
    $6$ & $2$ & $0$ & emit, go to $0$ & $\langle 0, \mathtt{emit} \rangle$ \\
    $7$ & $0$ & $0$ & zero: go to $3$ & $\langle 3, \mathtt{noop} \rangle$, a stop token \\
    \bottomrule
  \end{tabular}
  \caption{A counter machine and a run of its Route~A transformer on input $n = 2$. Each
  generated token is one machine step. ``Label'' is the machine's label before the step, and
  ``Counter~$0$'' is the counter's value before the step. The run generates four
  $\mathtt{emit}$ tokens, so the result is $4 = 2 \cdot 2$. It stops at
  $\langle 3, \mathtt{noop} \rangle$ because label~$3$ holds $\mathtt{halt}$. The generated
  tokens are checked in Lean with \texttt{\#guard\_msgs} (\texttt{LinAttnTC/Examples.lean}).}
  \label{tab:double}
\end{table}

\subsection{One simulation theorem for all three routes}
\label{sec:interface}

Each route supplies a \emph{representation relation} $\mathrm{Rep}(s, \tau, c)$, which says that
the model state $s$, whose last token is $\tau$, encodes the counter values $c$. The route then
proves four local facts:
\begin{enumerate}
  \item after reading $\mathtt{bos}$, the state encodes all-zero counters;
  \item \emph{feed}: if $s$ encodes $c$, then feeding any legal token $\tau'$ gives a state that
  encodes $c$ updated by the operation of $\tau'$ (legal means it never decrements a zero
  counter);
  \item \emph{decide}: if $s$ encodes $c$, then the machine's next token is the \emph{strict}
  winner of the logits, scoring higher than every other token;
  \item \emph{stop and output}: the stop and output tokens are the ones described above.
\end{enumerate}
From these facts we prove, once and for any recurrent model, that the model's decoding loop
respects the machine's step function in the sense of Mathlib's
\texttt{StateTransition.Respects}: every machine step matches exactly one decoding step, and
the machine halts exactly when decoding stops. Mathlib's \texttt{tr\_eval} then turns this into
equal results on every input (\texttt{Simulates.run\_eq}). A strict winner is needed because
greedy decoding breaks ties by a fixed order; a strict winner is chosen whatever that order is
(\texttt{S3c}).

So each route only has to build a transformer and prove facts 1--4. Table~\ref{tab:routes}
summarizes the three constructions.

\begin{table}[t]
  \centering
  \small
  \begin{tabular}{@{}llll@{}}
    \toprule
    & Route A (vanilla) & Route B (delta rule) & Route C (normalized) \\
    \midrule
    Vocabulary & \multicolumn{3}{l}{$2 + |L|(2k + 2)$ tokens in all three routes} \\
    Residual dimension & $2|L| + k + 2$ & $2|L| + 2k + 3$ & $2|L| + 2k + 3$ \\
    Heads in the layer & 1 & 2 ($\alpha = 1$) & 1 \\
    Key, value size per head & $k$, $1$ & $k$, $1$ & $1$, $k + 1$ \\
    Feed-forward width & $|L|$ & $2|L|$ & $2|L|$ \\
    State holds & counter $c_r$ & $1 - 2^{-a_r}$ and $1 - 2^{-b_r}$ & $c_r$, and a $\mathtt{bos}$ flag \\
    Head reads & $c_r$ & both slots of counter $r$ & $c_r / t$ and $1 / t$ \\
    Zero test & ReLU on an integer & sign of a tiny number & sign of $(c_r - \tfrac12)/t$ \\
    Bits of precision (on paper) & $O(\log t)$ & $O(t)$ & $O(\log t)$ \\
    Lean & \texttt{RouteA.lean} (D4) & \texttt{RouteB.lean} (D7) & \texttt{RouteC.lean} (D8) \\
    \bottomrule
  \end{tabular}
  \caption{The three constructions. Here $r$ is the counter tested by the current instruction,
  $t$ is the number of tokens read so far, and $a_r$ and $b_r$ count the increments and
  decrements of counter $r$, so $c_r = a_r - b_r$. The machine has $|L|$ labels and $k$ counters.
  The sizes are read off the types of \texttt{compileA}, \texttt{compileB} and \texttt{compileC};
  the bit counts are worked out on paper (Section~\ref{sec:main-theorem}).}
  \label{tab:routes}
\end{table}

\subsection{Route A: vanilla linear attention}
\label{sec:routeA}

Route A uses one vanilla head whose state $S$ is a row of $k$ numbers, one per counter. The key
of a token is the one-hot vector $e_r$ if its operation is $\mathtt{inc}\ r$ or
$\mathtt{dec}\ r$, and zero otherwise; its value is $+1$ for $\mathtt{inc}$ and $-1$ for
$\mathtt{dec}$. Since the write adds $v k^{\top}$, entry $r$ of $S$ is exactly the counter
$c_r$, an integer. The query is $e_r$, where $r$ is the counter tested by the current label's
instruction (zero if that instruction is not a test), so the readout is $o = c_r$.

The embedding also puts an indicator $I_\ell$ of the current label into the residual stream.
For each label $\ell$, the feed-forward network computes
$h_\ell = \mathrm{ReLU}(I_\ell - o)$. Because $o$ is a natural number, $h_\ell = 1$ exactly when
$\ell$ is the current label and the tested counter is zero (\texttt{S3a}). The unembedding is
linear in the $I_\ell$ and $h_\ell$. It gives the machine's next token a logit of exactly $1$
and every other token a logit of $0$, so the next token is a strict winner.

The state holds integers bounded by the number of steps $t$, so Route~A needs only
$O(\log t)$ bits of precision.

\subsection{A shared scoring layer for Routes B and C}
\label{sec:scoring}

Routes B and C never read a counter exactly. Each computes a \emph{decision value} $d_\ell$
that is negative if the tested counter is zero and positive otherwise, but may be very small.
A shared scoring layer turns this sign into the next token. The feed-forward network computes
$u_\ell = I_\ell\, d_\ell$ with two ReLUs, which is exact whenever $|d_\ell| \le 2$
(\texttt{S3b}). The unembedding gives both successors of a test score $I_\ell$, then subtracts
$u_\ell$ from the zero-branch successor and adds it to the nonzero-branch successor. So the
correct token scores $1 + |u_\ell|$, the other branch scores $1 - |u_\ell|$, and every other
token scores $0$. The correct token is a strict winner however small $|u_\ell|$ is. This is
where exact arithmetic and greedy decoding matter: argmax ignores the scale of the gap.

\subsection{Route C: normalized linear attention}
\label{sec:routeC}

Route C uses one normalized head with constant key and query $1$, so the normalizer
$z \cdot q$ is $t$, the number of tokens read so far. The value of a token is $+e_r$ for
$\mathtt{inc}\ r$, $-e_r$ for $\mathtt{dec}\ r$, plus a flag coordinate that is $1$ on
$\mathtt{bos}$ only. So the state is $(c_0, \dots, c_{k-1}, 1)$, and the readout divides it
by $t$, putting $c_r / t$ and $1 / t$ into the residual stream. The normalizer is positive
because $\mathtt{bos}$ has been read. For a label testing counter $r$, the decision value is
$d = c_r / t - \tfrac{1}{2} \cdot (1 / t)$. It is negative exactly when $c_r = 0$, and
$|d| \le 1$ because $c_r \le t$. The gap around zero is $1/(2t)$, which shrinks as the run
grows, but the numbers involved still need only $O(\log t)$ bits.

\subsection{Route B: the delta rule}
\label{sec:routeB}

The delta rule cannot add. With a one-hot key $e_r$ and $\alpha = 1$, a write moves slot $r$
toward the value: $s_r \leftarrow (1 - \beta)\, s_r + \beta v$. So a slot cannot simply count.
Route B instead uses two delta-rule heads, ``up'' and ``down''. Each writes the value $1$ with
strength $\beta = \tfrac12$ when it writes, and $\beta = 0$ otherwise. One write to slot $r$
gives $s_r \leftarrow (s_r + 1)/2$, so after $n$ writes the slot holds $1 - 2^{-n}$. The up head
writes slot $r$ on each $\mathtt{inc}\ r$ (and slot $0$ on each $\mathtt{a}$); the down head
writes slot $r$ on each $\mathtt{dec}\ r$. So the slots hold $\mathrm{up}_r = 1 - 2^{-a_r}$ and
$\mathrm{down}_r = 1 - 2^{-b_r}$, and the counter is $c_r = a_r - b_r$. Both queries select the
tested counter, and the decision value is
\[
  d = \tfrac{3}{2}\,\mathrm{up}_r - \mathrm{down}_r - \tfrac{1}{2}
    = 2^{-b_r} - \tfrac{3}{2} \cdot 2^{-a_r}.
\]
If $c_r = 0$, then $a_r = b_r$ and $d = -\tfrac12 \cdot 2^{-a_r} < 0$. If $c_r > 0$, then
$a_r \ge b_r + 1$ and $d \ge \tfrac14 \cdot 2^{-b_r} > 0$. Lean proves both signs
(\texttt{decB\_bounds}); the bound $\tfrac14 \cdot 2^{-b_r}$ is worked out on paper.

The gap is exponentially small in the number of steps, so Route~B needs about $t$ bits of
precision, against $O(\log t)$ for Routes A and C. Exact rational arithmetic handles this
without difficulty, and the scoring layer of Section~\ref{sec:scoring} needs only the sign.

\subsection{Minsky's theorem in Lean}
\label{sec:minsky}

To reach every partial recursive function, we prove Minsky's theorem
(Theorem~\ref{thm:minsky}) in a separate part of the development, with a compiler in two
stages.

\paragraph{Partial recursive functions to structured programs.}
We use Mathlib's \texttt{Nat.Partrec'}, which builds the partial recursive functions from zero,
successor and projections by composition, primitive recursion and unbounded search, and which
Mathlib proves equivalent to \texttt{Nat.Partrec}. The target is a small structured language
with $\mathtt{skip}$, $\mathtt{inc}\ r$, sequencing $p ;\, q$, and
$\mathtt{loop}\ r\ p$, meaning ``while $r \ne 0$, decrement $r$ and run $p$''. Its big-step
semantics says when a program, started in a given store, terminates in another; programs may
diverge. Each compiled function follows a calling convention: it reads its arguments from given
registers and leaves them unchanged, writes its result to an output register that starts at
zero, and leaves scratch registers at zero. Its specification is an ``if and only if'': the
program terminates in store $\sigma'$ exactly when $f$ is defined on the arguments and
$\sigma'$ is the initial store with the result written in. So divergence is covered as well.
Because programs may use as many registers as they need, no pairing function or G\"odel
numbering is required.

\paragraph{Structured programs to counter machines.}
A second compiler flattens structured programs into counter machines. Its labels are the
\emph{program points} of the source program, a type defined by recursion on the syntax, so
there is no address arithmetic. We prove the compiler correct in both directions: a terminating
program gives a halting run, and a halting run comes from a terminating program, so divergence
is preserved. Finally, we append an output loop that empties the result register with one
$\mathtt{out}$ per unit. The resulting machine computes $f$ in the sense of
Section~\ref{sec:counter}.

Composing this with the simulations gives Theorem~\ref{thm:main}: a partial recursive $f$ becomes
a counter machine, and the counter machine becomes a transformer of each type. The construction
is not efficient, since counter machines are slow, but efficiency is not our goal.

\subsection{Undecidable halting}
\label{sec:halting}

Theorem~\ref{thm:halting} follows in the usual way~\citep{turing1936computable}. Let $U$ be the
universal partial recursive function, $U(\langle c, n \rangle) = \varphi_c(n)$, built from
Mathlib's evaluator for codes of partial recursive functions. Its domain is not computable, by
reduction from Mathlib's undecidability of the halting problem. Applying
Theorem~\ref{thm:main} to $U$ gives a transformer of each type whose decoding stops on
$\mathtt{bos}\,\mathtt{a}^m$ exactly when $U(m)$ is defined, so its halting set is not
computable.

\section{The Lean Development}
\label{sec:lean}

\subsection{Organization}
\label{sec:organization}

The development uses Lean~4 (v4.33.0) and Mathlib (v4.33.0), its only dependency.
Table~\ref{tab:files} lists its parts. It has about 5,600 lines of Lean, counting comments and
documentation, plus about 1,200 lines of audit code.

\begin{table}[htb]
  \centering
  \small
  \begin{tabular}{@{}lp{0.55\textwidth}r@{}}
    \toprule
    Part & Contents & Lines \\
    \midrule
    \texttt{Model/}, \texttt{Basic} & heads, transformers, decoding, ReLU gadgets, argmax & 760 \\
    \texttt{Machine/} & counter machines & 100 \\
    \texttt{Simulation/} & the shared interface, the scoring layer, Routes A, B, C & 1,740 \\
    \texttt{Results/} & supporting results, universality, halting & 1,130 \\
    \texttt{Statements}, \texttt{Examples} & every headline statement in one file; executable tests & 490 \\
    \texttt{Minsky/} & Minsky's theorem and the unconditional theorems & 1,380 \\
    \texttt{Audit/} & challenge file, comparator, axiom audit, mutation test & 1,230 \\
    \bottomrule
  \end{tabular}
  \caption{Parts of the Lean development, with approximate line counts.}
  \label{tab:files}
\end{table}

The construction is computable, so we can also run it. A fast evaluator stores vectors in
arrays, and Lean proves it equal to the model the theorems are about
(\texttt{toRecLMFast\_eq}). Tests compile small counter machines into transformers of all three
types and check, with exact arithmetic, that the transformer generates the machine's steps and
outputs on small inputs (Table~\ref{tab:double}). Similar tests run the compiler of Section~\ref{sec:minsky}.

\subsection{From the architecture to Lean definitions}
\label{sec:formalization}

A theorem about transformers is only as convincing as its definition of a transformer. The
audit in Section~\ref{sec:audit} checks that we proved the statements we claim, but not that
the statements are about the right objects. This section gives the reader what is needed to
judge that. It lists which parts of a linear-attention transformer we formalized, gives the
Lean definition of each part, and says why the part is modeled the way it is.

\paragraph{What we formalized.}
We formalized the whole path from the prompt to the answer: the token embedding; the three
kinds of attention head and their gates; layers with several heads, a feed-forward network and
residual connections; the unembedding; the forward pass for one token, run as a recurrent
model; greedy decoding with stop tokens; and what it means for such a model to compute a
function. Table~\ref{tab:lean-defs} pairs each part with its usual definition and its Lean
definition. Appendix~\ref{app:lean} shows the Lean code of each part beside its usual
definition, with the reasons in more detail. We did not formalize training, softmax or full-attention layers, normalization
layers, short convolutions, positional encodings, sampling, or floating-point arithmetic. The
table compares our definitions with the architecture as it was introduced in the literature;
Section~\ref{sec:simplifications} and Appendix~\ref{app:deployed} compare them with deployed
models and discuss each part we left out.

\begin{table}[htbp]
  \centering
  \footnotesize
  \renewcommand{\arraystretch}{1.1}
  \begin{tabular}{@{}>{\raggedright\arraybackslash}p{0.13\textwidth}>{\raggedright\arraybackslash}p{0.22\textwidth}>{\raggedright\arraybackslash}p{0.25\textwidth}>{\raggedright\arraybackslash}p{0.32\textwidth}@{}}
    \toprule
    Part & Usual definition & Lean definition & Why we model it this way \\
    \midrule
    Numbers and vectors & Floating point; vectors in $\mathbb{R}^d$ & Exact rationals; \path{Vec}, a function from a finite index type to $\mathbb{Q}$ & Unbounded precision but no real numbers (see below). Index types name each coordinate by what it holds, such as a counter; this is $\mathbb{Q}^d$ renamed. \\ \addlinespace[1pt]
    Embedding & Token embedding plus positional encoding & \path{Transformer.embed}, a function of the token only & No positional encoding. Deployed linear-attention layers often use none (Section~\ref{sec:simplifications}). \\ \addlinespace[1pt]
    Linear-attention memory and readout & $S_t = S_{t-1} + v_t k_t^{\top}$; readout $S_t q_t$, or $S_t q_t / (z_t \cdot q_t)$~\citep{katharopoulos2020transformers} & \path{linUpdate}, \path{LinHead.write}, \path{LinHead.readout}; a flag \path{normalized} selects the readout & The same formulas, with feature map $\phi = \mathrm{id}$. Lean sets $0^{-1} = 0$, so a normalized construction must keep $z \cdot q > 0$. \\ \addlinespace[1pt]
    Parallel form & $o_t = \sum_{i \le t} (q_t \cdot k_i)\, v_i$ & \path{parallel_eq_recurrent} (\texttt{S1}) & Linear attention runs in the recurrent form at inference. \texttt{S1} proves that it equals the parallel form, for vanilla heads. \\ \addlinespace[1pt]
    Delta rule & $S_t = \alpha_t S_{t-1}(I - \beta_t k_t k_t^{\top}) + \beta_t v_t k_t^{\top}$~\citep{schlag2021linear,yang2025gated} & \path{deltaUpdate}, \path{DeltaHead.write}, \path{DeltaHead.readout} & The same formula. The rule is defined only as a recurrence; parallel training algorithms compute the same recurrence~\citep{yang2024parallelizing}. \\ \addlinespace[1pt]
    Gates $\alpha, \beta$ & Sigmoid of a linear function of the input & \path{Gate.eval}: $\mathrm{clamp}_{[0,1]}(w \cdot x + b)$ & The sigmoid is not a rational function. The clamp is its piecewise-linear analogue, the saturated-linear function of \citet{siegelmann1995computational}. \\ \addlinespace[1pt]
    Heads and causal masking & Concatenate the heads' outputs, then apply $W_O$; position $t$ sees every $i \le t$ & Each head has its own $W_O$ and the results are summed (\path{Layer.attend}); every head writes, then reads (\path{Layer.forward}) & Equivalent: $W_O$ applied to a concatenation is the sum of its blocks applied to the parts. Writing before reading includes the current token, as $i \le t$ does. \\ \addlinespace[1pt]
    Feed-forward network and block & $h = x + \mathrm{Attn}(x)$, $y = h + W_2\,\sigma(W_1 h + b_1) + b_2$, plus layer normalization & \path{FFN.apply} with \path{relu}; \path{Layer.forward}; any number of layers (\path{layers}) & The residual block and ReLU feed-forward network of \citet{vaswani2017attention}, without normalization. Deployed models use SwiGLU and normalization (Section~\ref{sec:simplifications}). \\ \addlinespace[1pt]
    Output & $\mathrm{softmax}(U h)$ over the vocabulary & Logits $U h$ (\path{unembed}) & Greedy decoding only needs the largest logit, and softmax does not change which logit is largest. \\ \addlinespace[1pt]
    Running on a sequence & The forward pass at each position & \path{Transformer.toRecLM}: the state is every head's memory plus the last output vector; \path{feed_out_irrelevant} & How linear attention runs at inference. The lemma: the next step uses only the memory and the new token. \\ \addlinespace[1pt]
    Decoding and result & Greedy or sampled; stop at an end-of-sequence token & \path{RecLM.step}: \path{argmax} with a fixed tie-break, append, stop on a stop token; \path{RecLM.run} returns a value in \texttt{Part}~$\mathbb{N}$ & Nothing happens outside the model. A strict winner is chosen whatever the tie-break (\texttt{S3c}). The result is the number of output tokens, undefined exactly when decoding never stops. \\ \addlinespace[1pt]
    ``Computes $f$'' & --- & \path{LinAttnComputable}, \path{DeltaComputable}, \path{NormAttnComputable} & One transformer for every input $n$; exactly one layer; every head of the named kind (Definition~\ref{def:computable}). \\
    \bottomrule
  \end{tabular}
  \caption{Each part of a linear-attention transformer, its usual definition, its Lean
  definition, and why we model it this way. Lean names are from \texttt{LinAttnTC/Model/} and
  \texttt{Basic.lean}; those in the last row are from \texttt{Results/Universality.lean}.}
  \label{tab:lean-defs}
\end{table}

\paragraph{Why these definitions.}
Four principles guided the choices in Table~\ref{tab:lean-defs}.

First, each definition follows a published formula. The linear-attention write and readouts
are those of \citet{katharopoulos2020transformers}. The delta rule is that of DeltaNet and
Gated DeltaNet~\citep{schlag2021linear,yang2024parallelizing,yang2025gated}. The layer is the
residual block of \citet{vaswani2017attention}. Where we changed something, the change is a
named substitution: a clamp for the sigmoid, and no normalization layers. Our ReLU feed-forward
network is the original one of \citet{vaswani2017attention}; deployed models use SwiGLU
instead (Section~\ref{sec:simplifications}).
Where two standard forms exist, we chose one and showed that it equals the other. \texttt{S1}
proves in Lean that the recurrent form of vanilla attention equals the parallel form. Summing
one output map per head equals the usual concatenation followed by a single output map, by
splitting that map into blocks.

Second, all numbers are exact rationals. This is the idealization the theorem needs, and no
more. It gives unbounded precision, so the attention memory can hold any counter value. It does
not give real numbers, which would let a fixed network compute beyond Turing
machines~\citep{siegelmann1994analog}. Rationals also keep every part of the model computable
and every comparison decidable. So \path{argmax} is a genuine function, and the constructions
can be run (Section~\ref{sec:organization}). Exact rationals also rule out the sigmoid and the
feature map $\mathrm{elu}(x) + 1$ of \citet{katharopoulos2020transformers}, which are not
rational functions; we use a clamp and the identity instead.

Third, nothing happens outside the model. The decoding loop only computes logits, takes the
argmax, appends the token and checks whether it is a stop token. Only the discrete token is fed
back: the previous output vector is never read again (\path{feed_out_irrelevant}). This rule is
what makes the theorem about attention. If a continuous vector were fed back, or a block were
run in a loop, the feed-forward network alone could act as a recurrent network of the kind that
\citet{siegelmann1995computational} proved universal, and attention would play no role. With
only tokens fed back, all unbounded memory must live in the attention state. The stop tokens
and output tokens are fixed sets of tokens, like an end-of-sequence token. Each check looks at a
single token, so it cannot hide any computation.

Fourth, one fixed model computes the whole function. In \path{LinAttnComputable}, the
transformer, its vocabulary and its dimensions are chosen before the input $n$, and the same
model must work for every $n$. A different model for each input would prove much less. The
class of models is also general. The definitions allow any number of layers and heads, any
finite vocabulary and dimensions, feed-forward networks with biases, and layers that mix head
types. The theorem then restricts this standard class to one layer whose heads are all of one
kind; it does not define a special class for the proof.

These are the definitions in the challenge file (Section~\ref{sec:audit}), so a reader can check
the statements against this table.

\subsection{What each idealization buys}
\label{sec:supporting}

Along the way we proved several smaller results. Besides serving as stepping stones, they show
that each ingredient of Theorem~\ref{thm:main} is needed.

\begin{itemize}
  \item \textbf{Unbounded generation is needed.} With any fixed budget of generated tokens, a
  model computes a total function, and it cannot even compute the identity with unary output
  (\texttt{S4}). Chain of thought must be allowed to run as long as the computation needs.
  \item \textbf{One layer without chain of thought sees only counts.} In a one-layer linear
  transformer without positional encoding, the memory after a prompt does not change if the
  prompt is reordered (\texttt{S5}). So such a model cannot recognize $a^n b^n$ in one pass,
  since $aabb$ and $abab$ look the same to it (\texttt{S6}). A two-layer model can
  (\texttt{D3}). A one-layer model can recognize the language of strings with equally many
  $a$'s and $b$'s, which is not regular (\texttt{S7}).
  \item \textbf{Unbounded precision is needed.} A delta-rule memory used as RAM, with one-hot
  keys, $\alpha = \beta = 1$ and finitely many possible values, has finitely many reachable
  states (\texttt{D1}). Any model with finitely many reachable states accepts only a regular
  language (\texttt{D2}). Together, these say that a RAM built from the delta rule, as
  in~\citet{agrawal2026qwenputer}, is a finite automaton. Conversely, the model in \texttt{S7}
  recognizes a non-regular language, so by \texttt{D2} it must reach infinitely many states:
  it really uses unbounded precision.
\end{itemize}

\subsection{What a reader has to trust}
\label{sec:audit}

Lean's kernel checks every proof, so the proofs need no human review. What a reader must check
is that the \emph{statements} say what we claim. To make this easy, the 13 headline theorems
(Theorems~\ref{thm:main} and~\ref{thm:halting} for each head type, Theorem~\ref{thm:minsky},
and six versions of the first two that assume Minsky's theorem) are restated in a separate \emph{challenge} file. It imports
only Mathlib and contains the 60 definitions and types the statements depend on, and nothing
else: no lemmas, no constructions. A comparator, modeled on the Lean community's
\texttt{comparator} tool, then checks that:
\begin{itemize}
  \item the challenge imports only Mathlib;
  \item every theorem stated in the challenge is proved in the project with the same type;
  \item every definition those statements depend on is identical, term for term, in both;
  \item the proofs use only Lean's three standard axioms (\texttt{propext},
  \texttt{Classical.choice} and \texttt{Quot.sound});
  \item the project's declarations pass the kernel again in a fresh environment that holds only
  Mathlib.
\end{itemize}
A separate audit confirms that all 2,212 declarations of the project use only those three
axioms, and that none is an \texttt{axiom}, an \texttt{opaque} constant, or an \texttt{unsafe}
or \texttt{partial} definition (apart from compiler-generated helpers that proofs cannot use).
To test the comparator itself, a mutation test makes seven small changes to the statements,
such as making every token a stop token or allowing a delta head where a vanilla head is
required. The comparator rejects all seven.

These checks cannot tell whether the definitions are the \emph{right} ones. If a definition in
the challenge were too permissive, the comparator would confirm that we proved the wrong
statement. That judgment is left to the reader, which is why Section~\ref{sec:defs} follows the
challenge definitions closely and Section~\ref{sec:formalization} pairs each of them with the
part of the architecture it models. The remaining trusted base is Lean's kernel, the three axioms,
and Mathlib's definitions, above all \texttt{Nat.Partrec}.

\section{Discussion}
\label{sec:discussion}

The introduction asked whether a modern neural sequence model can carry out exactly the
computation of any rule-following machine. Theorem~\ref{thm:main} says that it can. This
section asks what that shows about three questions: whether symbolic and sub-symbolic systems
can co-exist, what follows for Chomsky's arguments about language, and whether the assumption
of unbounded precision is a weakness.

\subsection{Symbols inside the network}
\label{sec:symbols}

Our transformers have two exact descriptions. In the first, a transformer is matrices, ReLUs
and an argmax over rational numbers: a sub-symbolic system by any standard. In the second, it
is a counter machine stepping through labeled instructions: a symbolic system in the sense
of~\citet{newell1976computer}. In the terms of \citet{marr1982vision}, Theorem~\ref{thm:main}
links three levels. Its statement is at the computational level: the function $f$. The counter
machine is the algorithmic level. The weights are the implementational level.

What makes the second description legitimate rather than a story we tell about the first? A
familiar worry is that, under some gerrymandered mapping, almost any physical system can be
said to implement almost any computation. \citet{chalmers1996rock} answers that a system
implements a computation only if some mapping from its states to the computation's states makes
the system's transitions mirror the computation's, reliably, for every state the computation
could be in, and not just along one actual run. Our simulation theorem is a statement of
exactly this kind. The relation $\mathrm{Rep}$ maps model states to machine configurations, and
Lean proves, in the sense of Mathlib's \texttt{StateTransition.Respects}, that every step of the
machine from \emph{any} configuration is matched by one decoding step of the model, and that
halting is matched by stopping (Section~\ref{sec:interface}). So the claim ``this network
implements this counter machine'' is not an interpretation laid over the network; it is a
theorem, checked by a machine.

This bears on the debate set up by \citet{fodor1988connectionism}. They argued that a network
can explain systematic, rule-like thought only by implementing a classical architecture, and
that a network that does so is ``mere implementation'', with nothing new to say about the
architecture of cognition. They never doubted that networks can implement classical machines;
our result confirms that premise, precisely and for an architecture in production use.
\citet{smolensky1988proper} took a different line: symbolic structure is real but lives at a
higher level of description, which is in general only \emph{approximately} valid for the
network's actual processing; on his later Integrated Connectionist/Symbolic view, the brain
realizes symbolic structures, such as grammatical rules, as patterns of neural
activity~\citep{smolensky2006harmonic}.

Our construction falls on Fodor and Pylyshyn's side of this distinction. Its symbolic
description is not approximate: it holds step for step, forever. So the network adds nothing
that the counter machine lacks, and in that sense it \emph{is} mere implementation. This gives
a precise answer to the question of whether the two kinds of system can co-exist. They can,
inside a single object, as two exact levels of description of the same weights. But this kind
of co-existence is the least interesting kind, because the neural level contributes only the
hardware. The co-existence that would matter for cognitive science is Smolensky's kind, in
which learned, graded processing only approximately realizes symbolic structure, and does
things the symbolic description misses. Whether trained language models are like that is an
empirical question, which our theorem does not answer. What it does rule out is the claim that
this architecture \emph{cannot} realize rule-following exactly. If trained models fail to
follow rules, the reason must lie in training and finite precision, not in the architecture.

\subsection{Chomsky: power is not the problem}
\label{sec:chomsky}

\citet{chomsky1957syntactic} argued that no finite-state device can generate English, because
English has dependencies nested to unbounded depth. \citet{shieber1985evidence} showed that the
cross-serial dependencies of Swiss German put natural language beyond even context-free
grammars. A linear-attention model with fixed-precision numbers has finitely many states, so it
is a finite-state device, and our result \texttt{D2} makes the consequence precise: whatever it
accepts is a regular language. Taken as models of linguistic competence, then, all deployed
language models fall to Chomsky's 1957 argument.

Theorem~\ref{thm:main} shows that the \emph{architecture} escapes this argument once precision is
unbounded. Already a single layer recognizes a non-regular language in one pass (\texttt{S7}),
and with chain of thought it computes every computable function. Notice that the move needed
here is the one Chomsky himself made for human beings. People also have finite memory, so they
too are, strictly, finite-state devices; \citet{miller1963finitary} accordingly separated
finite models of language \emph{users} from the unbounded grammars that describe their
knowledge. If a finite human can have unbounded competence, consistency requires granting the
same idealization to the network, or naming a principled difference between the two cases.

Chomsky's recent objection to language models runs in the opposite direction.
\citet{chomsky2023false} argue that these systems are too \emph{unconstrained}: they can learn
humanly impossible languages as easily as possible ones, so they cannot explain why human
languages are the way they are. Turing completeness does not answer this objection; it
sharpens it. Theorem~\ref{thm:main} says that the architecture can express every computable
language, possible or impossible. Our construction even works by counting, the operation at the
heart of its counter machines, while generative linguists have long held that grammatical rules
depend on hierarchical structure and never count. Turing completeness is a low bar: nearly every
expressive formalism meets it, so it cannot distinguish a system that is human-like from one
that is not. If language models are to explain human language, the explanation must come from
their constraints, such as their inductive biases and how they learn, and not from their power.
Our result thus answers the 1957 objection, as applied to the architecture, and strengthens the
2023 one.

\subsection{Unbounded precision as competence}
\label{sec:competence}

Theorem~\ref{thm:main} assumes exact rational arithmetic. With fixed precision, the same model
is a finite automaton (\texttt{D1}, \texttt{D2}). We argue that this is not a weakness of the
result but an instance of the distinction between competence and
performance~\citep{chomsky1965aspects}. A grammar describes a speaker's competence: the
unbounded set of sentences their knowledge determines. Performance is what the speaker
actually produces and understands, limited by memory and attention. No one can understand a
sentence with ten center-embedded relative clauses, but that is a fact about memory, not about
grammar. In the same way,
\citet{turing1936computable} modeled his machines on a person calculating with unlimited
paper, and we call a laptop a universal computer although its memory is finite.
Theorem~\ref{thm:main} is a claim about the architecture's competence: what it computes when its
one growing resource, precision, is not limited.

An idealization of this kind can be abused. \citet{siegelmann1994analog} showed that networks
with arbitrary \emph{real} weights compute functions that no Turing machine computes, by storing
infinitely many bits in one weight. Ours does nothing of the sort. Its weights are fixed
rationals with short descriptions; only the state grows, and every quantity in a run is
computable. The growth is also modest and known. In Routes A and C the state holds integers or
ratios bounded by the number of steps $t$, so it needs $O(\log t)$ bits, the rate at which the
bits of a counter grow in an ordinary computer. This is the same idealization that
register machines make, whose registers hold arbitrarily large
numbers~\citep{shepherdson1963computability}.

The three routes also show that one competence can come with very different performance.
All three compute the same functions, but Route B stores its information in values like
$1 - 2^{-n}$ and needs about $t$ bits. A rough calculation makes the difference concrete. In
bfloat16, a number format common in deployed models, a number carries 8 significant bits. So
Route B's slots stop being distinguishable after about 8 writes, while Route A's integer
counters stay exact up to 256. This calculation is ours and is not part of the Lean
development. Like two speakers with the same grammar and different memory spans, equivalent
constructions can differ greatly in what they can do in practice.

The analogy with memory is not perfect. A computer can be given more memory without changing
its program, while precision is fixed by the number format, and changing it changes every
arithmetic operation. Rounding error also accumulates, while our proofs assume exact
arithmetic. So the analogy supports reading Theorem~\ref{thm:main} as a competence result; it
does not support any claim about what deployed models can actually do.

\subsection{What the model simplifies, and what that costs}
\label{sec:simplifications}

Our transformer is a simplified version of the linear-attention layers used in deployed models
such as Qwen3-Next~\citep{qwen2025next} and Kimi Linear~\citep{kimi2025linear}.
Table~\ref{tab:simplifications} lists the differences. They fall into three groups, which cost
different things. Appendix~\ref{app:deployed} goes through every part of a deployed model, one by
one, and gives the reason for each choice.

\begin{table}[htb]
  \centering
  \small
  \begin{tabular}{@{}>{\raggedright\arraybackslash}p{0.29\textwidth}>{\raggedright\arraybackslash}p{0.25\textwidth}>{\raggedright\arraybackslash}p{0.38\textwidth}@{}}
    \toprule
    Deployed models & Our model & Can weights undo the difference? \\
    \midrule
    Many layers; some full-attention layers & One linear-attention layer & Yes: a layer with zero output weights passes its input through \\ \addlinespace[2pt]
    Short convolutions, output gates, L2-normalized queries and keys & None & Mostly: identity kernels, constant gates; our keys and queries are one-hot or zero \\ \addlinespace[2pt]
    Positional encoding & None & Not needed: deployed linear layers often use none \\
    \midrule
    RMSNorm on the residual stream and on head outputs & None & No \\ \addlinespace[2pt]
    SwiGLU feed-forward network & ReLU feed-forward network & No \\ \addlinespace[2pt]
    Sigmoid-style gates & Gates clamped to $[0,1]$ & No; only Route B uses gates \\
    \midrule
    Low-precision floating point & Exact rationals & No: this idealization is essential \\ \addlinespace[2pt]
    Bounded output, often sampled & Unbounded, greedy & No: unbounded output is essential \\ \addlinespace[2pt]
    Learned weights, subword vocabulary & Hand-set weights, machine-specific vocabulary & Not applicable: we study what the architecture can express \\
    \bottomrule
  \end{tabular}
  \caption{How our model differs from deployed linear-attention language models.}
  \label{tab:simplifications}
\end{table}

\paragraph{Parts we left out that weights can switch off.}
Deployed models stack many layers and mix in full-attention layers. A layer whose output
projections are zero adds nothing to the residual stream, so it passes its input through
unchanged, even when its input is normalized first. So adding layers of either kind costs our
construction nothing. Linear-attention layers like DeltaNet's and Gated DeltaNet's also apply a
short convolution after the query, key and value projections, and pass queries and keys through
SiLU and then normalize them to unit length~\citep{yang2024parallelizing,yang2025gated}. A
convolution that keeps only the current token is the identity, and our keys and queries are
one-hot vectors or zero, which SiLU followed by unit normalization leaves unchanged. Implementations that
add a small $\epsilon$ to the norm shrink them slightly, which changes no decision
(Appendix~\ref{app:deployed}). An output gate held constant only rescales
a head's output, which the output projection can undo. Some of these arguments need real
weights: SiLU of a nonzero rational number is irrational, so undoing it leaves the rationals
(Appendix~\ref{app:deployed}). For these parts the theorem should carry over, although we have not
proved this in Lean. Leaving out positional encoding is no simplification at all: Kimi Linear
uses none, leaving all positional information to its linear-attention
layers~\citep{kimi2025linear}, and decoder-only transformers without positional encoding train
well~\citep{kazemnejad2023impact}.

\paragraph{Parts we changed that weights cannot undo.}
Three differences are real gaps. First, deployed models normalize the residual stream before
each sublayer and normalize each head's output, and these normalizations matter for training
Gated DeltaNet~\citep{yang2025gated}. Normalization divides a vector by its size, and no choice
of weights turns that off. Every decision in our constructions is a sign test followed by an
argmax, and both survive division by a positive number, so we expect the constructions can be
adapted; but the attention readout is mixed into the residual stream before the decision, so
this needs a proof we have not done. Earlier Turing-completeness proofs omit normalization too
(Table~\ref{tab:precedents}), and two recent ones note that their constructions extend to
normalization layers with a technique of \citet{li2024chain}~\citep{li2025constant,brosamle2026expressive};
we have not checked whether it applies to ours. Second, deployed models use smooth activations such as
SwiGLU, which cannot reproduce ReLU exactly, and our gadgets rely on ReLU's exact corners. This
is a mild restriction: ReLU language models perform about as well as their SwiGLU and GELU
counterparts~\citep{mirzadeh2024relu}, and every proof in Table~\ref{tab:precedents} also uses
ReLU or a piecewise-linear function. Third, only Route B uses gates, and it needs the decay
gate to equal $1$ exactly. Its write strength causes no problem: a head's key is zero whenever
the head does not write, and then the write leaves the state unchanged whatever $\beta$ is, so
the constant $\beta = \tfrac12$, which a sigmoid gives exactly at $0$, would do. But a decay gate
computed with a sigmoid can approach $1$ without reaching it, and any decay below $1$ slowly
erases the counts. So Route B covers the delta rule of DeltaNet~\citep{yang2024parallelizing},
which has no decay gate, and Gated DeltaNet only with its decay gate held at $1$. The clamp
itself is not new: it is the saturated-linear activation of \citet{siegelmann1995computational},
which \citet{perez2021attention} and \citet{bhattamishra2020computational} also use.

Routes A and C also use the two classic forms of linear attention that later models abandoned.
\citet{qin2022devil} showed that the normalized form of Route C has unbounded gradients, which
make training unstable, and that simply deleting the normalizer, as in Route A, makes the
attention unbounded and training fails; deployed models instead normalize the head's output.
Route C also spreads attention evenly over the whole past, which \citet{qin2022devil} identify
as a weakness for language modeling. Here it is exactly what lets the model count.

\paragraph{Idealizations.}
The remaining differences are not simplifications of the architecture but idealizations of how
it is run, and Section~\ref{sec:supporting} shows that two of them are necessary: with fixed
precision the model accepts only regular languages (\texttt{D1}, \texttt{D2}), and with a fixed
budget of generated tokens it computes only total functions (\texttt{S4}). Every proof in
Table~\ref{tab:precedents} makes both idealizations, or trades the first for a context window
that grows~\citep{li2025constant} or for a model that grows~\citep{brosamle2026expressive}.
Linear attention cannot make that trade, because its context is a fixed-size state.
\citet{steifer2026hybrid} proves a result in the same direction: under constant precision, a pure
Gated DeltaNet decoder whose state holds $o(N)$ bits cannot solve a simple retrieval task on
length-$N$ prompts, even with an unbounded scratchpad. Section~\ref{sec:competence} argued that these are the idealizations of competence we make for
speakers and computers. Greedy decoding is the temperature-zero setting of deployed models, and
the decoding used by \citet{qiu2025ask}, \citet{jiang2026softmax} and \citet{li2025constant};
\citet{schuurmans2024autoregressive} made a deployed model universal under temperature-zero
decoding, with a modified decoding loop.
With sampling, the wrong token has positive probability at every step. Route A's winning margin
of $1$ can be scaled up to make errors rare, but not impossible; the margins of Routes B and C
shrink as a run grows, so sampling would eventually derail them. Finally, like every construction in Table~\ref{tab:precedents}, our
weights are written by hand, our vocabulary is written for one machine, and input and output
are unary. This is less
restrictive than it looks: the transformer built for the universal function $U$
(Section~\ref{sec:halting}) is a single fixed model that runs any program given in its input,
as one CPU runs any program in memory. But nothing in our result suggests that training on text
would find such weights.

\paragraph{Could such a model be a useful language model?}
Some of our choices appear in useful language models: no positional encoding, ReLU, greedy
decoding. Others would make a poor one: a single layer is far too small, training without
normalization is unstable at scale, Routes A and C use attention forms that train badly, and
exact rational arithmetic is far too slow. But this is not the question the theorem answers.
Apart from the gaps above, a deployed-style model, with more layers and with the switchable
parts kept, would still contain our construction as a special setting of its weights. Whether a model can be \emph{trained} to
contain it, or anything like it, is a different and open question.

\paragraph{Are the simplifications justified?}
For a theorem about what an architecture can express, we think they are, for three reasons.
First, every idealization we make has precedents (Table~\ref{tab:precedents}): omitting
normalization, piecewise-linear nonlinearities (including the clamp we use for gates), exact or
growing-precision arithmetic, hand-set weights, greedy decoding and unbounded generation all
appear in earlier Turing-completeness proofs. Precedent shows that the field accepts these
idealizations, not that they are harmless, and recent work criticizes them
directly~\citep{jiang2026softmax,brosamle2026expressive}; so it is only the first reason.
Second, most of our simplifications \emph{remove} parts, and a result that holds without a part
is stronger whenever the weights can switch that part off. What we gain is a statement short
enough for a reader to check, with 60 definitions in the challenge file, and proofs that Lean
can check exactly, with no error analysis. Third, the idealizations we keep are exactly the
ones our supporting results show to be necessary, and for linear attention unbounded precision
is forced rather than conventional.

In three respects our model is also closer to deployed ones than earlier constructions. It uses
its attention mechanism exactly as defined, where most earlier proofs replace softmax with hard
attention. It uses no positional encoding, where several use nonstandard
ones~\citep{li2025constant}. And only discrete tokens pass from one step to the next, where
\citet{perez2021attention} and \citet{bhattamishra2020computational} feed back real-valued
vectors. The honest gaps are normalization layers, smooth activations and sigmoid decay gates,
which our proof does not cover, and finite precision and training, about which it says
nothing.

\paragraph{Other limitations.}
Simulating partial recursive functions with counter machines is very slow. We prove Turing
completeness but not the converse. And as Section~\ref{sec:audit} explains, the Lean checks
guarantee the proofs but not the definitions: whether \texttt{Transformer} and
\texttt{LinAttnComputable} capture what a linear-attention transformer is and does is for the
reader to judge.

\section{Conclusion}
\label{sec:conclusion}

We proved in Lean that one-layer transformers with vanilla linear attention, normalized linear
attention or the delta rule are Turing complete under chain-of-thought decoding with exact
rational arithmetic, and that their halting problem is undecidable. The proof simulates counter
machines one token per step, stores the counters in the attention state, and includes a Lean
proof of Minsky's theorem. Philosophically, the result shows that a symbolic machine can be
realized exactly inside a sub-symbolic architecture, with the implementation relation itself a
checked theorem. It answers Chomsky's finite-state argument as applied to the architecture,
while sharpening his objection that such models are too unconstrained to explain human
language. And it reads the assumption of unbounded precision as what it is: an idealization of
competence, of the same kind we make for speakers and for computers.

\bibliographystyle{plainnat}
\bibliography{references}

\appendix

\section{From a Deployed Model to Ours, Part by Part}
\label{app:deployed}

The two appendices trace one chain. This appendix compares a deployed linear-attention language
model with the model of Section~\ref{sec:defs}: for every part of the deployed model, it says
whether we kept, changed or removed it, and why that is acceptable for our theorem.
Appendix~\ref{app:lean} then compares the model of Section~\ref{sec:defs} with its Lean
definitions. Section~\ref{sec:simplifications} discusses the main points of this appendix in
prose.

\paragraph{The reference model.}
We compare with the hybrid models built from Gated DeltaNet layers, such as
Qwen3-Next~\citep{qwen2025next}, and with Kimi Linear~\citep{kimi2025linear}, whose
linear-attention layer extends Gated DeltaNet with one decay rate per channel. Such a model is a
stack of blocks. In three blocks out of four the token mixer is a linear-attention layer, and in
the fourth it is a full softmax-attention layer. Each block normalizes its input before the token
mixer and before the feed-forward layer, which is usually a mixture of experts. Inside a Gated DeltaNet
layer, queries, keys and values pass through a linear map, a short convolution and SiLU; queries
and keys are then normalized to unit length; the decay gate $\alpha$ and the write strength
$\beta$ are computed from linear maps; and the output is normalized and gated before the output
projection~\citep{yang2025gated}. Where the original linear transformer
of~\citet{katharopoulos2020transformers} differs, we say so.

\paragraph{Verdicts.}
Each part gets one of six verdicts.
\begin{itemize}
  \item \emph{Kept}: our model has the same part; only the weights differ.
  \item \emph{Switch-off}: we left the part out, but weights exist that make it do nothing in a
  deployed model, so a deployed model with those weights contains our construction. These are
  arguments on paper; Lean proves the theorem only for the model without the part.
  \item \emph{Harmless}: we changed the part, but the change cannot affect which token is
  generated.
  \item \emph{Gap}: a real difference that our proof does not cover.
  \item \emph{Idealized}: we run the model in an idealized way. Where the idealization is
  \emph{necessary}, our supporting results (Section~\ref{sec:supporting}) show that no
  Turing-completeness result can do without it.
  \item \emph{Out of scope}: the part concerns training or speed, not what the trained model
  computes.
\end{itemize}

\newcommand{\vd}[1]{\emph{#1}}
\newcolumntype{P}[1]{>{\raggedright\arraybackslash}p{#1\textwidth}}

\begin{table}[!htb]
  \centering
  \footnotesize
  \renewcommand{\arraystretch}{1.15}
  \begin{tabular}{@{}P{0.13}P{0.21}P{0.14}P{0.10}P{0.31}@{}}
    \toprule
    Part & Deployed model & Our model & Verdict & Why this is acceptable \\
    \midrule
    Number of layers & Many blocks & One block & \vd{Switch-off} & A block whose output projections are zero adds nothing to the residual stream, so it passes its input through, even with normalization in front of it. \\ \addlinespace[2pt]
    Full-attention layers & One block in four uses softmax attention~\citep{qwen2025next,kimi2025linear} & None & \vd{Switch-off} & The same argument: zero output projections. \\ \addlinespace[2pt]
    Normalization before each sublayer & RMSNorm~\citep{zhang2019rmsnorm}; zero-centered in Qwen3-Next~\citep{qwen2025next} & None & \vd{Gap} & It divides by the vector's size, and no weights turn that off. Our decisions are sign tests and an argmax, which survive division by a positive number, so we expect the construction adapts; we have not proved it. \\ \addlinespace[2pt]
    Residual connections & Around each sublayer & The same & \vd{Kept} & The residual block of \citet{vaswani2017attention}. \\ \addlinespace[2pt]
    Mixture of experts & A router picks a few experts per token, and a shared expert always runs~\citep{qwen2025next,kimi2025linear} & One feed-forward network & \vd{Switch-off} & If every routed expert has zero output weights, only the shared expert contributes. A gate on the shared expert, held constant, only rescales it. \\ \addlinespace[2pt]
    Feed-forward activation & SwiGLU~\citep{shazeer2020glu} & ReLU & \vd{Gap} & SwiGLU is smooth and cannot reproduce ReLU's exact corners, which our gadgets use. ReLU language models perform about as well~\citep{mirzadeh2024relu}, and ReLU is the original transformer's choice. \\
    \bottomrule
  \end{tabular}
  \caption{The model as a whole and its blocks.}
  \label{tab:deployed-blocks}
\end{table}

\begin{table}[!htb]
  \centering
  \footnotesize
  \renewcommand{\arraystretch}{1.15}
  \begin{tabular}{@{}P{0.13}P{0.21}P{0.14}P{0.10}P{0.31}@{}}
    \toprule
    Part & Deployed model & Our model & Verdict & Why this is acceptable \\
    \midrule
    Projections & $W_Q$, $W_K$, $W_V$, $W_O$ & The same & \vd{Kept} & --- \\ \addlinespace[2pt]
    Short convolution & A small causal convolution on $q$, $k$, $v$ & None & \vd{Switch-off} & A kernel that keeps only the current token, with zero bias, is the identity. \\ \addlinespace[2pt]
    Feature map on $q$, $k$ & SiLU, then normalization to unit length; $\mathrm{elu}+1$ in the 2020 model & The identity & \vd{Switch-off}; for $\mathrm{elu}+1$: \vd{Harmless} for C, \vd{Gap} for A & Our queries and keys are one-hot, zero, or the constant $1$. SiLU scales such a vector and unit normalization scales it back, so it is unchanged. Code that adds a small $\epsilon$ inside the square root shrinks each key and query by a factor $\gamma$ just below $1$. This is harmless. Route A reads a nonzero counter as at least $\gamma^2$, still above $\tfrac12$. Route C's normalization cancels $\gamma$. Route B's readout after $a$ writes becomes $1 - \rho^a$ with $\rho = 1 - \gamma^2/2$, in place of $1 - 2^{-a}$. Its decision, with the same weights, becomes $\rho^b - \tfrac32 \rho^a$, which has the right sign whenever $\rho < \tfrac23$. The 2020 map $\mathrm{elu}+1$ turns zero entries into $1$, so Route A's one-hot keys would no longer pick out one counter. Route C, which has the 2020 model's normalized form, is unaffected: its key and query are the constant $1$, $\mathrm{elu}(1)+1 = 2$, and the normalization cancels this constant. \\ \addlinespace[2pt]
    Activation on values & SiLU & None & \vd{Harmless} for B; \vd{Gap} for A, C & Route B's values are all $1$, so SiLU only rescales them, to $\mathrm{SiLU}(1) = e/(e+1)$. The weights absorb this, but only with a real weight, since the constant is irrational. Routes A and C use values $+1$ and $-1$, which SiLU would distort; they model classic linear attention, which has no value activation. \\ \addlinespace[2pt]
    \bottomrule
  \end{tabular}
  \caption{Inside a linear-attention layer, part 1: what goes into the memory. The deployed layer
  is Gated DeltaNet; Kimi Linear's layer differs only where noted.}
  \label{tab:deployed-layer}
\end{table}

\begin{table}[!htb]
  \centering
  \footnotesize
  \renewcommand{\arraystretch}{1.15}
  \begin{tabular}{@{}P{0.13}P{0.21}P{0.14}P{0.10}P{0.31}@{}}
    \toprule
    Part & Deployed model & Our model & Verdict & Why this is acceptable \\
    \midrule
    Memory update & Gated delta rule; one decay per channel in Kimi Linear & Delta rule (B); sum (A, C) & \vd{Kept} for B; A and C model the classic layer & Route B's update is the delta rule; with every decay equal to $1$, the per-channel version is the same rule. Routes A and C use the additive update of classic linear attention~\citep{katharopoulos2020transformers}, which a delta-rule layer cannot produce, so they cover that layer, not Gated DeltaNet. \\ \addlinespace[2pt]
    Decay gate $\alpha$ & Computed from the input, strictly between $0$ and $1$~\citep{yang2025gated} & Clamped; Route B needs $\alpha = 1$ & \vd{Gap} for B & Any decay below $1$ slowly erases the counts, and the deployed gate never reaches $1$. Route B covers DeltaNet, which has no decay, and Gated DeltaNet with its decay held at $1$. \\ \addlinespace[2pt]
    Write strength $\beta$ & A sigmoid of a linear map & Clamped; in Lean, $\tfrac12$ when the head writes and $0$ otherwise & \vd{Harmless} & A head's key is zero whenever it does not write, and then $\beta$ has no effect. So the constant $\beta = \tfrac12$, the sigmoid's value at $0$, gives the same run. This is an argument on paper; the Lean construction uses $0$ there. \\ \addlinespace[2pt]
    Heads & Several per layer & One or two & \vd{Kept}; extra heads \vd{Switch-off} & Our layers can have several heads too. Extra heads with zero output maps add nothing. \\ \addlinespace[2pt]
    Head dimensions & The same key and value size in every head & Small, and different in each route & \vd{Switch-off} & Pad keys, queries and values with zero coordinates. They add nothing to $q \cdot k$ or to the readout, and SiLU and unit normalization keep them zero. \\ \addlinespace[2pt]
    Output normalization & RMSNorm on each head's output~\citep{yang2025gated,kimi2025linear} & None & \vd{Gap} & Part of the normalization gap. Route B compares the readouts of two heads, and normalizing each separately would change that comparison. \\ \addlinespace[2pt]
    Output gate & SiLU (Gated DeltaNet) or sigmoid (Kimi Linear) of a linear map, multiplied in & None & \vd{Switch-off} & A constant gate only rescales the output, which $W_O$ undoes. A sigmoid gate with zero weights is the constant $\tfrac12$. A SiLU gate needs an input that is the same for every token, such as the sum of the label indicators; its constant value is irrational, so undoing it needs a real weight. \\
    \bottomrule
  \end{tabular}
  \caption{Inside a linear-attention layer, part 2: the memory, the heads and the output.}
  \label{tab:deployed-layer2}
\end{table}

\begin{table}[!htb]
  \centering
  \footnotesize
  \renewcommand{\arraystretch}{1.15}
  \begin{tabular}{@{}P{0.13}P{0.21}P{0.14}P{0.10}P{0.31}@{}}
    \toprule
    Part & Deployed model & Our model & Verdict & Why this is acceptable \\
    \midrule
    Vocabulary & Subword tokens of natural language & A small vocabulary written for one machine & \vd{Harmless} & Our tokens can be any distinct tokens of a larger vocabulary. Give every other token a zero row in the output layer: its logit is $0$, and the winning logit is always at least $1$, so it never wins. \\ \addlinespace[2pt]
    Token embedding & A learned table & A table set by hand & \vd{Kept} & --- \\ \addlinespace[2pt]
    Positional encoding & None in the linear-attention layers; RoPE in Qwen3-Next's full-attention layers~\citep{qwen2025next}; none at all in Kimi Linear~\citep{kimi2025linear} & None & \vd{Kept} & The same as deployed linear-attention layers. Kimi Linear leaves all positional information to them. Qwen3-Next's RoPE sits only in its full-attention layers, which can be switched off (Table~\ref{tab:deployed-blocks}). \\ \addlinespace[2pt]
    Final normalization & RMSNorm before the output layer, as in the Llama design that Gated DeltaNet follows~\citep{yang2025gated} & None & \vd{Switch-off} & Set its scale to $1$ (in the zero-centered version, set the learned weight to $0$). It then divides the final vector by a positive number. If the output layer has no bias, as in Llama-style models, every logit is divided by the same number, which changes neither the argmax nor a strict winner. \\ \addlinespace[2pt]
    Output layer & Logits, then softmax & Logits & \vd{Harmless} & Greedy decoding needs only the largest logit, and softmax does not change which one that is. \\
    \bottomrule
  \end{tabular}
  \caption{Input and output.}
  \label{tab:deployed-io}
\end{table}

\begin{table}[!htb]
  \centering
  \footnotesize
  \renewcommand{\arraystretch}{1.15}
  \begin{tabular}{@{}P{0.13}P{0.21}P{0.14}P{0.10}P{0.31}@{}}
    \toprule
    Part & Deployed model & Our model & Verdict & Why this is acceptable \\
    \midrule
    Decoding & Sampling at some temperature, or greedy & Greedy & \vd{Idealized} & Greedy decoding is sampling at temperature $0$, and earlier proofs use it too (Table~\ref{tab:precedents}). With sampling, errors become rare but not impossible. \\ \addlinespace[2pt]
    Speculative decoding & A multi-token prediction module in Qwen3-Next~\citep{qwen2025next} & None & \vd{Out of scope} & A speed-up. With greedy verification it generates the same tokens as plain greedy decoding. \\ \addlinespace[2pt]
    Stopping & An end-of-sequence token & Stop tokens & \vd{Kept} & A fixed set of tokens, each checked on its own. \\ \addlinespace[2pt]
    Length of a run & Capped at a maximum & Unbounded & \vd{Idealized}, necessary & With any fixed budget of tokens the model computes only total functions (\texttt{S4}). \\ \addlinespace[2pt]
    Numbers & Low-precision floating point & Exact rationals & \vd{Idealized}, necessary & With finite precision, a fixed-size memory has finitely many values, so the model accepts only regular languages (\texttt{D2}). For linear attention, unbounded precision is forced. \\ \addlinespace[2pt]
    Weights & Learned by training & Set by hand & \vd{Out of scope} & The theorem is about what the architecture can express, not what training finds. \\ \addlinespace[2pt]
    How a layer is computed & Chunkwise parallel kernels for training and for reading the prompt; the recurrence for generation~\citep{kimi2025linear} & The recurrence & \vd{Kept} & Both compute the same function: \texttt{S1} for vanilla attention, and the algorithm of \citet{yang2024parallelizing} for the delta rule. \\
    \bottomrule
  \end{tabular}
  \caption{Running the model.}
  \label{tab:deployed-run}
\end{table}

\subsection*{Why each verdict is acceptable}

Tables~\ref{tab:deployed-blocks}--\ref{tab:deployed-run} list the parts. Here are the reasons
behind each verdict.

\paragraph{Kept.}
These parts are the same in both models. Only their weights differ, and our weights are set by
hand. The theorem asks only that \emph{some} weights work, so this is no difference at all.

\paragraph{Switch-off.}
The theorem says that the architecture can compute every computable function for some choice of
weights. If a deployed model has an extra part, but some weights make that part do nothing, then
the deployed model with those weights is our model, and it computes the same function. Every
switch-off argument in the tables gives such weights: zero output projections for extra blocks
and for full-attention layers, zero routed experts, an identity convolution, a constant gate.
Two arguments use what our construction already does. SiLU followed by unit normalization leaves
our one-hot queries and keys unchanged; if the normalization adds a small $\epsilon$, it shrinks
them slightly, which changes no decision (Table~\ref{tab:deployed-layer}). A final normalization divides every logit by the same
positive number, so greedy decoding picks the same token. These arguments are on paper only:
Lean proves the theorem for the model without these parts.

\paragraph{Harmless.}
These changes cannot affect which token is generated. Softmax does not change which logit is
largest. A vocabulary can be renamed and enlarged with tokens that never win. A write strength
of $\tfrac12$ is a value that a sigmoid takes. A value activation that maps the single value $1$
to a constant only rescales Route B's memory, which the next linear map undoes.

\paragraph{A caveat about real numbers.}
Some switch-off and harmless arguments leave the rational numbers. SiLU, the sigmoid and the
square root inside a normalization are not rational functions, and $\mathrm{SiLU}(1) = e/(e+1)$ is
irrational. So undoing a SiLU on Route B's values, or a constant SiLU gate, needs a real weight.
These arguments hold in exact real arithmetic, one step further from our Lean setting than the
others; deployed models compute all of these functions in floating point anyway. The real weights
needed are specific constants such as $1 + e^{-1}$, not the arbitrary real weights that let a
network compute beyond Turing machines~\citep{siegelmann1994analog}.

\paragraph{Gaps.}
Four differences are not covered by our proof.
\begin{enumerate}
  \item \emph{Normalization}, before each sublayer and on each head's output. It divides by a
  vector's size, and no weights turn it off. Our decisions survive division by a positive number,
  but the attention readout is mixed with other terms before a decision is made, so adapting the
  construction needs a proof we have not done. Earlier Turing-completeness proofs also omit
  normalization (Table~\ref{tab:precedents}).
  \item \emph{Smooth activations.} SwiGLU and SiLU cannot reproduce ReLU's corners. ReLU models
  perform about as well~\citep{mirzadeh2024relu}, and every earlier proof in
  Table~\ref{tab:precedents} uses ReLU or another piecewise-linear function.
  \item \emph{A decay gate below $1$.} Route B needs the decay to be exactly $1$. So it covers
  DeltaNet, and Gated DeltaNet only with its decay held at $1$.
  \item \emph{A value activation on signed values.} Routes A and C write the values $+1$ and $-1$,
  and SiLU would map them to numbers of different sizes, so the memory would drift away from the
  counts. This matters only for a layer that adds, as Routes A and C do, and also applies SiLU to
  its values. A Gated DeltaNet layer uses the delta rule instead, which Route B handles, and for
  Route B the activation is harmless.
\end{enumerate}
Section~\ref{sec:simplifications} discusses the first three in more detail.

\paragraph{Idealized.}
Exact numbers and unbounded generation are necessary: our supporting results show that a model
with finite precision, or with a fixed budget of generated tokens, cannot be Turing complete
(Section~\ref{sec:supporting}). For linear attention, finite precision is especially limiting,
because the context is a fixed-size memory rather than a growing list of tokens. Greedy decoding
is not necessary in the same sense, but it is the standard setting for proofs like ours
(Table~\ref{tab:precedents}) and the temperature-zero setting of deployed models.

\paragraph{Out of scope.}
Training and speculative decoding change how a model is obtained or how fast it runs, not which
function the architecture can compute. Our result says nothing about whether training would find
weights like ours.

\FloatBarrier

\section{The Lean Definitions, Part by Part}
\label{app:lean}

This appendix sets the Lean definition of each part of the model beside the usual definition of
that part, and says why it is written the way it is. Section~\ref{sec:formalization} summarizes the
same material in Table~\ref{tab:lean-defs}. The code is copied from the repository; only
documentation comments are removed, and each listing names its file and lines. Definitions
inside a \texttt{namespace} are written with their short names; for example \texttt{write} inside
\texttt{namespace LinHead} is \texttt{LinHead.write}.

A few pieces of Mathlib notation recur. A matrix \texttt{Matrix m n $\mathbb{Q}$} is a function
from row indices \texttt{m} and column indices \texttt{n} to $\mathbb{Q}$. \texttt{M *$_v$ x} is the
matrix--vector product $Mx$, \texttt{x $\cdot_v$ y} is the dot product $x \cdot y$,
\texttt{vecMulVec v k} is the outer product $v k^{\top}$, and \texttt{c $\bullet$ M} multiplies
by the scalar $c$. Angle brackets $\langle a, b\rangle$ build a structure from its fields, and
\texttt{a$^{-1}$} is the inverse, with $0^{-1} = 0$.

\subsection{Numbers and vectors}
\label{app:numbers}

\paragraph{Usual definition.} Weights and activations are floating-point numbers, and a vector
is an element of $\mathbb{R}^d$.

\paragraph{In Lean.}
\leanfile{Model/LinearAttention.lean}{line 19}
\begin{lstlisting}
abbrev Vec (ι : Type) := ι → ℚ
\end{lstlisting}
\leanfile{Basic.lean}{lines 26, 29}
\begin{lstlisting}
def relu (x : ℚ) : ℚ := max x 0

def clamp01 (x : ℚ) : ℚ := max 0 (min x 1)
\end{lstlisting}

\paragraph{How they match.} A vector over an index type $\iota$ is a function from $\iota$ to
$\mathbb{Q}$. With $\iota = \{0, \dots, d-1\}$ this is exactly $\mathbb{Q}^d$. Every dimension
in the model (residual stream, keys, values, hidden units, heads, vocabulary) is such a finite
type. \texttt{relu} is $\max(x, 0)$, and \texttt{clamp01} is $\max(0, \min(x, 1))$.

\paragraph{Why.} Exact rationals give unbounded precision without real numbers. Real weights
would let a fixed network compute beyond Turing machines~\citep{siegelmann1994analog}.
Rationals also keep the model computable and every comparison decidable, so the constructions
can be run (Section~\ref{sec:organization}). Index types let a construction name a coordinate by
what it holds, such as ``the indicator of label $\ell$'' or ``counter $r$'', instead of by a
number. \texttt{clamp01} is the rational stand-in for the sigmoid used in gates
(Section~\ref{app:delta}).

\subsection{The attention memory}
\label{app:memory}

\paragraph{Usual definition.} In its recurrent form, linear attention keeps
$S_t = \sum_{i \le t} v_i k_i^{\top}$ and $z_t = \sum_{i \le t} k_i$, both zero before the first
token~\citep{katharopoulos2020transformers}.

\paragraph{In Lean.}
\leanfile{Model/LinearAttention.lean}{lines 32--39}
\begin{lstlisting}
@[ext]
structure HeadMem (K Vd : Type) where
  S : Matrix Vd K ℚ
  z : Vec K

instance : Zero (HeadMem K Vd) := ⟨⟨0, 0⟩⟩
\end{lstlisting}

\paragraph{How they match.} \texttt{S} is the matrix $S$, with rows indexed by value coordinates
and columns by key coordinates, so that $S q$ is defined. \texttt{z} is the key sum $z$. The zero
memory is $S_0 = 0$, $z_0 = 0$.

\paragraph{Why.} All three kinds of head use the same memory type, so one layer can hold heads of
different kinds (Section~\ref{app:heads}). Vanilla heads update $z$ but never read it; delta-rule
heads leave it unchanged.

\subsection{Vanilla and normalized linear attention}
\label{app:linear}

\paragraph{Usual definition.} A head computes $q = W_Q x$, $k = W_K x$ and $v = W_V x$ from the
residual vector $x$, updates $S \leftarrow S + v k^{\top}$ and $z \leftarrow z + k$, and outputs
$S q$ (vanilla) or $S q / (z \cdot q)$ (normalized). It adds $W_O$ times its output to the
residual stream~\citep{katharopoulos2020transformers}.

\paragraph{In Lean.}
\leanfile{Model/LinearAttention.lean}{lines 24--25, 47--57, 64--65, 70--72, 75--76}
\begin{lstlisting}
def linUpdate (S : Matrix Vd K ℚ) (k : Vec K) (v : Vec Vd) : Matrix Vd K ℚ :=
  S + vecMulVec v k

structure LinHead (D K Vd : Type) where
  WQ : Matrix K D ℚ
  WK : Matrix K D ℚ
  WV : Matrix Vd D ℚ
  WO : Matrix D Vd ℚ
  normalized : Bool

def write (h : LinHead D K Vd) (m : HeadMem K Vd) (x : Vec D) : HeadMem K Vd :=
  ⟨linUpdate m.S (h.WK *ᵥ x) (h.WV *ᵥ x), m.z + h.WK *ᵥ x⟩

def readout (h : LinHead D K Vd) (m : HeadMem K Vd) (x : Vec D) : Vec Vd :=
  let q := h.WQ *ᵥ x
  if h.normalized then (m.z ⬝ᵥ q)⁻¹ • (m.S *ᵥ q) else m.S *ᵥ q

def read (h : LinHead D K Vd) (m : HeadMem K Vd) (x : Vec D) : Vec D :=
  h.WO *ᵥ h.readout m x
\end{lstlisting}

\paragraph{How they match.} \texttt{linUpdate} is $S + v k^{\top}$. \texttt{write} computes
$k = W_K x$ and $v = W_V x$ and updates both $S$ and $z$. \texttt{readout} computes $q = W_Q x$
and returns $S q$, or, when the flag \texttt{normalized} is set, $(z \cdot q)^{-1} (S q)$.
\texttt{read} applies $W_O$.

\paragraph{Why.} We use the recurrent form because it is how linear attention runs one token at
a time; Section~\ref{app:parallel} shows it equals the parallel form. The feature map is the
identity, $\phi(q) \cdot \phi(k) = q \cdot k$: the map $\mathrm{elu}(x) + 1$ of
\citet{katharopoulos2020transformers} is not rational. Vanilla and normalized heads differ only
in the readout, so one structure with a flag covers both. Lean's inverse is total, with
$0^{-1} = 0$, so a normalized construction must keep $z \cdot q$ positive; Route~C does, because
$z \cdot q$ is the number of tokens read, and \texttt{bos} is always read first.

\subsection{The parallel form}
\label{app:parallel}

\paragraph{Usual definition.} Causal linear attention is usually written in parallel form:
$o_t = \sum_{i \le t} (q_t \cdot k_i)\, v_i$.

\paragraph{In Lean.}
\leanfile{Model/LinearAttention.lean}{lines 87--88, 108--111}
\begin{lstlisting}
def linState (kvs : List (Vec K × Vec Vd)) : Matrix Vd K ℚ :=
  kvs.foldl (fun S kv => linUpdate S kv.1 kv.2) 0

theorem parallel_eq_recurrent (kvs : List (Vec K × Vec Vd)) (q : Vec K) :
    (kvs.map fun kv => (q ⬝ᵥ kv.1) • kv.2).sum = linState kvs *ᵥ q := by
  rw [linState, foldl_linUpdate_mulVec]
  simp
\end{lstlisting}

\paragraph{How they match.} \texttt{parallel\_eq\_recurrent} holds for any list \texttt{kvs} of
(key, value) pairs. Its left side is $\sum_i (q \cdot k_i)\, v_i$; its right side is $S q$, where $S$
is built from the zero matrix by \texttt{linUpdate}, one pair at a time. A vanilla head's
\texttt{write} applies the same \texttt{linUpdate} to each token it reads. So, taking for
\texttt{kvs} the keys and values of the tokens read so far, the theorem says that the head's readout
equals the parallel form. This is \texttt{S1}.

\paragraph{Why.} The model is defined in recurrent form, and this theorem shows that nothing is
lost against the parallel definition. It covers vanilla heads. The normalizer of a normalized
head is $z \cdot q = \sum_i q \cdot k_i$ by the same linearity, which we do not state separately.

\subsection{The delta rule and its gates}
\label{app:delta}

\paragraph{Usual definition.} DeltaNet and Gated DeltaNet update
$S_t = \alpha_t S_{t-1}(I - \beta_t k_t k_t^{\top}) + \beta_t v_t k_t^{\top}$ and read $S_t q_t$.
The gates are sigmoids of linear functions of the input; DeltaNet has no decay gate, so
$\alpha_t = 1$~\citep{schlag2021linear,yang2024parallelizing,yang2025gated}.

\paragraph{In Lean.}
\leanfile{Model/DeltaNet.lean}{lines 21--23, 26--30, 33, 43--55, 62--63, 66--67, 70--71}
\begin{lstlisting}
def deltaUpdate [Fintype K] [DecidableEq K] (α β : ℚ) (S : Matrix Vd K ℚ) (k : Vec K)
    (v : Vec Vd) : Matrix Vd K ℚ :=
  α • (S * (1 - β • vecMulVec k k)) + β • vecMulVec v k

structure Gate (D : Type) where
  w : Vec D
  b : ℚ

def Gate.eval [Fintype D] (g : Gate D) (x : Vec D) : ℚ := clamp01 (g.w ⬝ᵥ x + g.b)

structure DeltaHead (D K Vd : Type) where
  WQ : Matrix K D ℚ
  WK : Matrix K D ℚ
  WV : Matrix Vd D ℚ
  WO : Matrix D Vd ℚ
  α : Gate D
  β : Gate D

def write (h : DeltaHead D K Vd) (m : HeadMem K Vd) (x : Vec D) : HeadMem K Vd :=
  ⟨deltaUpdate (h.α.eval x) (h.β.eval x) m.S (h.WK *ᵥ x) (h.WV *ᵥ x), m.z⟩

def readout (h : DeltaHead D K Vd) (m : HeadMem K Vd) (x : Vec D) : Vec Vd :=
  m.S *ᵥ (h.WQ *ᵥ x)

def read (h : DeltaHead D K Vd) (m : HeadMem K Vd) (x : Vec D) : Vec D :=
  h.WO *ᵥ h.readout m x
\end{lstlisting}

\paragraph{How they match.} \texttt{deltaUpdate} is the formula above, with \texttt{1} the
identity matrix. \texttt{write} evaluates both gates on the current residual vector $x$, computes
$k$ and $v$ as before, and leaves $z$ unchanged. \texttt{readout} is $S q$.

\paragraph{Why.} The sigmoid is not a rational function, so each gate is
$\mathrm{clamp}_{[0,1]}(w \cdot x + b)$ instead. This is the saturated-linear function of
\citet{siegelmann1995computational}, which earlier Turing-completeness proofs also use.
Making $\alpha$ a gate covers both DeltaNet (a constant gate with value $1$) and Gated DeltaNet.
The delta rule is defined only as a recurrence; parallel training algorithms compute the same
recurrence~\citep{yang2024parallelizing}.

\subsection{Heads}
\label{app:heads}

\paragraph{In Lean.}
\leanfile{Model/Transformer.lean}{lines 31--35, 40--42, 50--52, 55--57, 62--64, 67--69}
\begin{lstlisting}
inductive Head (D K Vd : Type) where
  | lin (h : LinHead D K Vd)
  | delta (h : DeltaHead D K Vd)

def IsVanilla : Head D K Vd → Prop
  | lin h => h.normalized = false
  | delta _ => False

def IsNormalized : Head D K Vd → Prop
  | lin h => h.normalized = true
  | delta _ => False

def IsDelta : Head D K Vd → Prop
  | lin _ => False
  | delta _ => True

def write : Head D K Vd → HeadMem K Vd → Vec D → HeadMem K Vd
  | lin h => h.write
  | delta h => h.write

def read : Head D K Vd → HeadMem K Vd → Vec D → Vec D
  | lin h => h.read
  | delta h => h.read
\end{lstlisting}

\paragraph{How they match.} A \texttt{Head} is either a linear head or a delta-rule head, and
\texttt{write} and \texttt{read} call the matching definition. \texttt{IsVanilla},
\texttt{IsNormalized} and \texttt{IsDelta} say which kind a head is.

\paragraph{Why.} One type for all heads makes the general class of transformers broad: a layer
may mix head kinds. The three predicates then pick out the three pure classes that the theorems
are about.

\subsection{The feed-forward network}
\label{app:ffn}

\paragraph{Usual definition.} $\mathrm{FFN}(y) = W_2\, \mathrm{ReLU}(W_1 y + b_1) + b_2$, as in
\citet{vaswani2017attention}.

\paragraph{In Lean.}
\leanfile{Model/Transformer.lean}{lines 76--84, 87--88, 91--92}
\begin{lstlisting}
structure FFN (D Hid : Type) where
  W1 : Matrix Hid D ℚ
  b1 : Vec Hid
  W2 : Matrix D Hid ℚ
  b2 : Vec D

def FFN.hidden [Fintype D] (f : FFN D Hid) (x : Vec D) : Vec Hid :=
  fun i => relu ((f.W1 *ᵥ x) i + f.b1 i)

def FFN.apply [Fintype D] [Fintype Hid] (f : FFN D Hid) (x : Vec D) : Vec D :=
  f.W2 *ᵥ f.hidden x + f.b2
\end{lstlisting}

\paragraph{How they match.} \texttt{hidden} is $\mathrm{ReLU}(W_1 y + b_1)$, and \texttt{apply}
is $W_2$ times that plus $b_2$.

\paragraph{Why.} This is the original transformer's feed-forward network. Deployed models use
SwiGLU instead (Section~\ref{sec:simplifications}). The constructions rely on ReLU's exact
corners, through the gadgets \texttt{S3a} and \texttt{S3b}.

\subsection{Layers}
\label{app:layer}

\paragraph{Usual definition.} A layer computes $h = x + \mathrm{MultiHead}(x)$ and
$y = h + \mathrm{FFN}(h)$~\citep{vaswani2017attention}. Multi-head attention concatenates the
heads' outputs and applies one output map $W_O$. With causal masking, position $t$ attends to
every position $i \le t$, including itself.

\paragraph{In Lean.}
\leanfile{Model/Transformer.lean}{lines 97--101, 104, 111--112, 118--122, 126--132}
\begin{lstlisting}[basicstyle=\ttfamily\scriptsize]
structure Layer (D H K Vd Hid : Type) where
  heads : H → Head D K Vd
  ffn : FFN D Hid

abbrev LayerMem (H K Vd : Type) := H → HeadMem K Vd

def Layer.attend (ℓ : Layer D H K Vd Hid) (m : LayerMem H K Vd) (x : Vec D) : Vec D :=
  x + ∑ h, (ℓ.heads h).read (m h) x

def Layer.forward (ℓ : Layer D H K Vd Hid) (m : LayerMem H K Vd) (x : Vec D) :
    LayerMem H K Vd × Vec D :=
  let m' : LayerMem H K Vd := fun h => (ℓ.heads h).write (m h) x
  let y := ℓ.attend m' x
  (m', y + ℓ.ffn.apply y)

def stackForward :
    List (Layer D H K Vd Hid) → List (LayerMem H K Vd) → Vec D → List (LayerMem H K Vd) × Vec D
  | [], _, x => ([], x)
  | ℓ :: ls, ms, x =>
    let r := ℓ.forward (ms.headD 0) x
    let r' := stackForward ls ms.tail r.2
    (r.1 :: r'.1, r'.2)
\end{lstlisting}

\paragraph{How they match.} \texttt{Layer.forward} first lets every head write the current
residual vector $x$ into its memory, giving \texttt{m'}. \texttt{Layer.attend} then reads every
head from the updated memory and adds the sum to $x$, giving $h$. Finally the feed-forward network
is added residually. \texttt{stackForward} runs a token through a list of layers, passing each
layer its own memory. The memory list always has one entry per layer: \texttt{initMem} starts
with one, and \texttt{stackForward} returns one per layer. So the fallback \texttt{headD 0}, which
reads a missing entry as the zero memory, is never used.

\paragraph{Why.} Writing before reading includes the current token, which is what $i \le t$ says.
Summing one output map per head is the same as concatenating and applying one map: split that map
into blocks, one per head. The block has no normalization (Section~\ref{sec:simplifications}).

\subsection{The transformer, run one token at a time}
\label{app:transformer}

\paragraph{Usual definition.} A transformer language model embeds each token, adds a positional
encoding, applies its layers, and turns the final vector $h$ into next-token probabilities
$\mathrm{softmax}(U h)$.

\paragraph{In Lean.}
\leanfile{Model/Transformer.lean}{lines 140--146, 151--152, 159--160, 163--164, 176, 179, 183--184, 191--197, 201--203}
\begin{lstlisting}
structure Transformer (V D H K Vd Hid : Type) where
  embed : V → Vec D
  layers : List (Layer D H K Vd Hid)
  unembed : Matrix V D ℚ

def IsVanilla (T : Transformer V D H K Vd Hid) : Prop :=
  ∀ ℓ ∈ T.layers, ∀ h, (ℓ.heads h).IsVanilla

def IsNormalized (T : Transformer V D H K Vd Hid) : Prop :=
  ∀ ℓ ∈ T.layers, ∀ h, (ℓ.heads h).IsNormalized

def IsDelta (T : Transformer V D H K Vd Hid) : Prop :=
  ∀ ℓ ∈ T.layers, ∀ h, (ℓ.heads h).IsDelta

abbrev Mem (_T : Transformer V D H K Vd Hid) : Type := List (LayerMem H K Vd)

def initMem (T : Transformer V D H K Vd Hid) : T.Mem := T.layers.map fun _ => 0

def forward (T : Transformer V D H K Vd Hid) (m : T.Mem) (τ : V) : T.Mem × Vec D :=
  stackForward T.layers m (T.embed τ)

def toRecLM (T : Transformer V D H K Vd Hid) (stop isOut : V → Bool) : RecLM V where
  State := T.Mem × Vec D
  init := (T.initMem, 0)
  feed s τ := T.forward s.1 τ
  logits s := T.unembed *ᵥ s.2
  stop := stop
  isOut := isOut

theorem feed_out_irrelevant (T : Transformer V D H K Vd Hid) (stop isOut : V → Bool)
    (m : T.Mem) (x x' : Vec D) (τ : V) :
    (T.toRecLM stop isOut).feed (m, x) τ = (T.toRecLM stop isOut).feed (m, x') τ := rfl
\end{lstlisting}

\paragraph{How they match.} \texttt{embed}, \texttt{layers} and \texttt{unembed} are the three
parts. \texttt{forward} embeds a token and runs it through the layers. \texttt{toRecLM} turns the
transformer into a recurrent language model: its state is every head's memory together with the
final vector of the most recent token, reading a token is \texttt{forward}, and the logits are
\texttt{unembed} times the final vector. \texttt{IsVanilla}, \texttt{IsNormalized} and \texttt{IsDelta} say that every head of every
layer is of that kind.

\paragraph{Why.} The embedding depends on the token only, so there is no positional encoding
(Section~\ref{sec:simplifications}). The logits are not passed through softmax: greedy decoding
needs only the largest logit, and softmax does not change which one that is. Running the model one
token at a time with a fixed-size memory is exactly how linear attention runs at inference.
\texttt{feed\_out\_irrelevant}, proved by \texttt{rfl}, shows that reading a token ignores the
previous token's final vector. So only the memory and the discrete token carry information from
one step to the next. Without this, a continuous vector fed back into the network could do the
whole computation, as in a recurrent network~\citep{siegelmann1995computational}, and attention
would play no role.

\subsection{Decoding}
\label{app:decoding}

\paragraph{Usual definition.} A language model generates text by repeatedly choosing a next
token, greedily or by sampling, appending it, and stopping at an end-of-sequence token.

\paragraph{In Lean.}
\leanfile{Model/RecLM.lean}{lines 18--31, 38, 41, 57--63, 66--67, 72, 76--80, 84--85}
\begin{lstlisting}
structure RecLM (V : Type) where
  State : Type
  init : State
  feed : State → V → State
  logits : State → V → ℚ
  stop : V → Bool
  isOut : V → Bool

def feedAll (s : M.State) (ts : List V) : M.State := ts.foldl M.feed s

def read (ts : List V) : M.State := M.feedAll M.init ts

structure DecState where
  s : M.State
  last : V
  nOut : ℕ

def start (b : V) (rest : List V) : M.DecState :=
  ⟨M.read (b :: rest), (b :: rest).getLast (List.cons_ne_nil _ _), 0⟩

def next (s : M.State) (default : V) : V := argmax (M.logits s) default

def step (st : M.DecState) : Option M.DecState :=
  if M.stop st.last then none
  else
    let τ := M.next st.s st.last
    some ⟨M.feed st.s τ, τ, st.nOut + if M.isOut τ then 1 else 0⟩

def run (b : V) (rest : List V) : Part ℕ :=
  (StateTransition.eval M.step (M.start b rest)).map DecState.nOut
\end{lstlisting}
\leanfile{Basic.lean}{lines 105--106}
\begin{lstlisting}
def argmax {V : Type} [FinEnum V] (f : V → ℚ) (default : V) : V :=
  ((FinEnum.toList V).argmax f).getD default
\end{lstlisting}

\paragraph{How they match.} A \texttt{RecLM} has a state, a way to read a token (\texttt{feed}),
logits, and the two sets of tokens of the decoding convention. \texttt{start} reads the nonempty
prompt. \texttt{step} stops if the last token is a stop token; otherwise it takes the
\texttt{argmax} of the logits, feeds that token back, and counts it if it is an output token.
\texttt{run} applies \texttt{step} until it stops, using Mathlib's \texttt{StateTransition.eval},
and returns the number of output tokens. \texttt{argmax} breaks ties in favor of the token that
comes first in a fixed order of the vocabulary.

\paragraph{Why.} The loop does only what greedy decoding does, so no computation is hidden
outside the model. Greedy decoding is sampling at temperature zero. The tie-break never matters in
our constructions, because the correct token always wins strictly (\texttt{S3c}). The stop and
output tokens are fixed sets of single tokens, like an end-of-sequence token, so they cannot hide
computation either. The result is a partial number (\texttt{Part}~$\mathbb{N}$), undefined
exactly when decoding never stops. Keeping \texttt{RecLM} separate from the transformer lets the
simulation theorem be proved once for any recurrent model (Section~\ref{sec:interface}).

\subsection{What it means to compute a function}
\label{app:computes}

\paragraph{In Lean.}
\leanfile{Results/Universality.lean}{lines 37--42}
\begin{lstlisting}
def LinAttnComputable (f : ℕ →. ℕ) : Prop :=
  ∃ (V D H K Vd Hid : Type) (_ : FinEnum V) (_ : Fintype D) (_ : Fintype H) (_ : Fintype K)
    (_ : DecidableEq K) (_ : Fintype Vd) (_ : Fintype Hid)
    (T : Transformer V D H K Vd Hid) (stop isOut : V → Bool) (bos a : V),
    T.IsVanilla ∧ T.layers.length = 1 ∧
      ∀ n, (T.toRecLM stop isOut).run bos (List.replicate n a) = f n
\end{lstlisting}

\paragraph{How they match.} This is Definition~\ref{def:computable}. There must exist a finite
vocabulary and finite dimensions, a transformer \texttt{T}, a decoding convention, and tokens
\texttt{bos} and \texttt{a}, such that every head is vanilla, there is exactly one layer, and for
every $n$, decoding from $\mathtt{bos}\,\mathtt{a}^n$ gives $f(n)$ as a partial value.
\texttt{DeltaComputable} and \texttt{NormAttnComputable} are the same, with \texttt{IsDelta} or
\texttt{IsNormalized} in place of \texttt{IsVanilla}.

\paragraph{Why.} Everything is chosen before $n$, so one fixed transformer computes the whole
function; a separate model for each input would prove much less. Input and output are unary, as
for Mathlib's \texttt{Nat.Partrec}. Because the equation is between partial values, it says both
that decoding stops exactly when $f(n)$ is defined and that it then gives $f(n)$ output tokens.

\end{document}